\documentclass{article}
\usepackage{ijcai27}

\usepackage{times}
\usepackage{soul}
\usepackage{url}
\usepackage[hidelinks]{hyperref}
\usepackage[utf8]{inputenc}
\usepackage[small]{caption}
\usepackage{graphicx}
\usepackage{amsmath}
\usepackage{amsthm}
\usepackage{booktabs}
\usepackage[switch]{lineno}
\usepackage{enumitem}
\usepackage{listings}
\usepackage{array}

\usepackage{amsmath,amssymb,amsthm}
\usepackage[ruled,vlined,linesnumbered]{algorithm2e}
\usepackage{comment}
\usepackage{booktabs}
\usepackage{forest}
\usepackage{xcolor}
\usepackage{url}

\SetCommentSty{mycommfont}
\DontPrintSemicolon
\SetKwInput{KwInput}{Input}
\SetKwInput{KwOutput}{Output}

\newtheorem{corollary}{Corollary}
\newtheorem{proposition}{Proposition}

\newtheorem{example}{Example}

\newcommand{\EU}{\mathit{EU}}

\lstdefinelanguage{prolog}{
  morecomment=[l]\%,
  commentstyle=\color{green!50!black}\itshape,
  sensitive=true
}

\title{DTLPAC: Arithmetic Circuit for Scalable Decision-Theoretic Logic Programming}
\author{
Zequan Huang$^{1,2}$\and
Damiano Azzolini$^{3}$\and
Fabrizio Riguzzi$^{4}$\and
Jacques Robin$^{2}$\and\\
Antoine Leblanc$^{1,2}$\and
Nourhène Ben Rabah$^{1}$\And
Bénédicte Le Grand$^{1}$\\
\affiliations
$^1$Center for Research in Informatics, University of Paris 1 Panthéon-Sorbonne, France\\
$^2$esieaLab, Engineering School of Informatics, Electronics and Automation, France\\
$^3$Department of Environmental and Prevention Sciences, University of Ferrara, Italy\\
$^4$Department of Mathematics and Computer Science, University of Ferrara, Italy\\
\emails
\{zequan.huang, antoine.leblanc, jacques.robin\}@esiea.fr,
\{nourhene.ben-rabah, benedicte.le-grand\}@univ-paris1.fr,
\{damiano.azzolini, fabrizio.riguzzi\}@unife.it
}
\date{}

\begin{document}

\maketitle

\begin{abstract}
Decision-theoretic logic programs (DTLPs) provide a declarative framework for knowledge representation and decision-making under uncertainty. They combine the first-order, relational representation of logic programs with the probability, decision, and utility semantics of decision networks.
To solve DTLPs, the leading technique is based on knowledge compilation.
However, existing solutions scale poorly, as they either compile the full decision theory or enumerate decision strategies exhaustively.
To address this, we present DTLPAC, an approximate solver for one-shot DTLPs that reformulates and compiles the expected utility objective into an arithmetic circuit amenable to efficient gradient-based optimization.
Furthermore, we develop a $k$-best variant of DTLPAC based on partial compilation to handle large, probability-heavy DTLPs beyond the reach of exact compilation.
The experimental evaluation across two benchmark DTLP families shows that DTLPAC outperforms the state of the art, often by several orders of magnitude in runtime and circuit size. Moreover, we find that DTLPAC computes an optimal strategy for all 102 benchmark DTLPs solved by at least an exact solver within 24 hours, nearly four times as many as the state-of-the-art approximate solver.
\end{abstract}

\section{Introduction}
\label{sec:introduction}
Probabilistic reasoning plays a central role in artificial intelligence~\cite{de2016statistical}, where Bayesian networks (BNs) provide a popular formalism for probabilistic inference.
However, such inference is computationally hard, i.e., $\mathsf{\#P}$-complete in the worst case~\cite{roth1996hardness}.
To address this, \emph{knowledge compilation (KC)}~\cite{darwiche2002knowledge} has emerged as a promising approach, compiling a probabilistic model into a circuit representation such as an arithmetic circuit (AC)~\cite{darwiche2003differential}.
Then, a probabilistic inference query to the model can be answered via weighted model counting over the circuit in time linear in its size.

Probabilistic logic programs (PLPs) provide an expressive, declarative framework for modeling uncertainty, and have a tight relation with BNs~\cite{riguzzi2023foundations}. Under the distribution semantics~\cite{taisuke1995statistical}, PLPs can be used as blueprints for constructing BNs with discrete variables---a setting of broad practical relevance, as BNs with continuous variables
are often approximated through discretization~\cite{koller2009probabilistic}.
PLPs are particularly attractive because their rule-based nature can expose useful local structure already at the modeling level, favoring KC~\cite{fierens2015inference}.
In BNs, by contrast, exploiting local structure such as determinism and context-specific independence typically requires extracting it from conditional probability tables during compilation~\cite{chavira2008probabilistic}.

Beyond probabilistic inference, \textit{decision-theoretic logic programs (DTLPs)} extend PLPs for decision-making under uncertainty, with the ability to optimize decision strategies based on their expected utility~\cite{van2010dtproblog}.
Since PLPs subsume BNs with discrete variables~\cite{vennekens2004logic}, DTLPs are at least as expressive as discrete Bayesian decision networks (also called influence diagrams)~\cite{shachter1986evaluating}, providing a promising formalism for decision-making in domains with rich logical and relational structure, such as social networks~\cite{van2010dtproblog} and power grids~\cite{latour2022exact}.

However, existing exact DTLP solvers~\cite{van2010dtproblog,eiter2024aspmc} can only handle relatively small DTLPs. It has been shown that, as DTLPs grow in size, exact solving quickly becomes impractical and must give way to approximate methods~\cite{derkinderen2020algebraic}.
Yet, DTLP solving still lacks a scalable KC pipeline together with an efficient decision optimization method for the compiled objective. As prior work does, we focus on solving one-shot DTLPs, in which all decisions are committed simultaneously, without intermediate observations.

In this paper, we close the above gap with DTLPAC, a new KC-based, gradient-driven approximate solver for DTLPs. Unlike existing DTLP solvers that compile the full decision theory, DTLPAC targets the utility-specific objective, i.e., the expected utility expressed over the proofs of the utility goals, by exploiting its multi-affine representation.
Intuitively, this avoids reasoning over the exponentially large space of possible worlds specified by the theory, and instead focuses on the proofs of the utility goals, which can be much more succinct. Unlike the other existing solvers that also target the utility-specific objective but exhaustively map deterministic strategies to their utilities, DTLPAC first compiles this objective under a multi-affine representation into an AC. It then optimizes the strategy through iterative gradient ascent over the AC, while avoiding the distorted optimization geometry caused by the binary encoding of multi-valued decisions in KC. 

Moreover, for large, probability-heavy DTLPs that are beyond the reach of exact compilation of the utility-specific objective, we develop a partial compilation variant of DTLPAC based on $k$-best search~\cite{kimmig2008efficient}, offering a controllable trade-off between scalability and accuracy. Crucially, such partial compilation is enabled by targeting the utility-specific objective rather than the full decision theory, whose global structure resists meaningful approximation. Finally, computational experiments on two benchmark DTLP families demonstrate that DTLPAC achieves substantial scalability gains over existing exact and approximate solvers, and markedly higher accuracy than the approximate ones.

Our contributions can be summarized as follows:
\begin{itemize}[nosep,leftmargin=*]
    \item We develop DTLPAC, a new approximate DTLP solver based on KC and gradient-based optimization. Compared to the state of the art, DTLPAC provides improved scalability in both the compilation and the optimization stages.
    \item We develop a $k$-best partial compilation variant of DTLPAC for large, probability-heavy DTLPs that are beyond the reach of exact compilation.
    \item We compare DTLPAC with the state of the art on two benchmark DTLP families. The results show that DTLPAC finds an optimal strategy for all 102 benchmark DTLPs solved by an exact solver within 24 hours, nearly four times as many as the state-of-the-art approximate solver.
\end{itemize}

\section{DTLP Background and Problem Setting}
\label{sec:background}
Before describing DTLPAC, we formally define DTLPs and the problem we address, starting with a brief review of logic programming~\cite{lloyd1987foundations}.

\subsection{Logic Programs}
In logic programming, an \emph{atom} is an expression of the form $p$ (e.g., $\texttt{dry}$) or $p(t_1, \ldots, t_n)$ (e.g., $\texttt{trusts}(\texttt{a},X)$), where $p$ is a relation symbol and each term $t_i$ is a constant (lowercase) or variable (uppercase); a \emph{literal} is an atom or its negation, denoted $not(\cdot)$; a \emph{deterministic clause} $head \leftarrow body$ asserts that the atom $head$ holds whenever the conjunction of literals $body$ does. A clause with an empty body is written simply as $\mathit{head}$. A logic program is a finite set of deterministic clauses.

A clause (or literal) is \textit{ground} if it contains no variables. A \textit{substitution} $\theta$ maps variables to terms. We use $e{\theta}$ to denote the application of the substitution $\theta$ to an expression $e$ (a literal, or a conjunction of literals). For example, $\texttt{trusts}(\texttt{a},X)\theta=\texttt{trusts}(\texttt{a},\texttt{b})$ with $\theta : X \mapsto \texttt{b}$.

We consider logic programs with a \emph{total well-founded model} $m$, defined as the set of its true ground atoms (i.e., a Herbrand interpretation)~\cite{van1991well}.\footnote{We further restrict ourselves to \emph{acyclic} logic programs~\cite{apt1991acyclic} to simplify the development of Prop.~\ref{prop:multiaffine-reformulation} below and the $k$-best partial compilation variant of DTLPAC (see Sec.~\ref{sec:pkc}).}

\subsection{Probabilistic Logic Programs (PLPs)}
A probabilistic logic program $\mathcal{T}$ extends a logic program with the ability to express uncertainty. It consists of a finite set of annotated-disjunction (AD) clauses~\cite{vennekens2004logic}. Each AD clause $\mathcal{C}\in\mathcal{T}$ has the form
\begin{equation*}
\pi_{1}::h_{1}; \dots; \pi_{l}::h_{l} \leftarrow body.
\end{equation*}
where $\pi_i$ is the probability ($\in [0,1]$) associated with atom $h_i$. For each substitution $\theta_i$ grounding $\mathcal{C}$, the resulting ground clause $\mathcal{C}_i$ specifies a discrete random variable taking values in $\{h_{1}\theta_i, \ldots, h_{l}\theta_i, \bot\}$ with probability distribution $(\pi_{1}, \ldots, \pi_{l}, 1-\sum_{k=1}^{l}\pi_k)$; the residual mass $1-\sum_{k=1}^{l}\pi_k \geq 0$ is assigned to the implicit \emph{null} outcome $\bot$.

\paragraph{Distribution Semantics of PLPs.}
A probabilistic logic program $\mathcal{T}$ specifies a probability distribution over \emph{possible worlds}. To obtain a world $\omega$, we independently sample, for each ground AD clause $\mathcal{C}_i$, one outcome from its associated random variable: if a head $h_j\theta_i$ is sampled, then $\mathcal{C}_i$ is replaced by the deterministic clause $h_j\theta_i \leftarrow body\theta_i$; if $\bot$ is sampled, then $\mathcal{C}_i$ is dropped. The sampled $\omega$ specifies a logic program. The weight of $\omega$, $\Pr(\omega \mid \mathcal{T})$, is the product of its sampled outcomes' probabilities; these weights sum to 1 across worlds, and thus form a probability distribution over them. We say that an atom $a$ is true in a world $\omega$, written $\omega\models a$, iff $a \in m_{\omega}$, where $m_{\omega}$ is the model of $\omega$. The probability that the atom $a$ is true in a randomly selected world according to $\mathcal{T}$ is
\begin{equation}
\label{query_prob}
\Pr(a \mid \mathcal{T}) = \sum_{\omega\,:\, \omega \,\models\, a} \Pr(\omega \mid \mathcal{T}).
\end{equation}

\subsection{Decision-Theoretic Logic Programs (DTLPs)}
A decision-theoretic logic program is a triple $\mathcal{DT} \triangleq (\mathcal{T}, \mathcal{V}, \mathcal{U})$, where $\mathcal{T}$ is a PLP, $\mathcal{V}$ is a set of \emph{decision clauses}, and $\mathcal{U}$ is a set of \emph{utilities}.

\paragraph{Decisions ($\mathcal{V}$).}
A decision clause $\mathcal{DC} \in \mathcal{V}$ has the form
\begin{equation*}
?::d_1; \dots; ?::d_l,
\end{equation*}
representing a choice among decision atoms $\{d_1, \ldots, d_l\}$ along with the implicit \emph{null} decision $d_{\bot}$ (i.e., choose nothing). Each grounding of $\mathcal{DC}$ specifies a \emph{semantic decision variable} $\mathcal{D}_i$ over its ground \emph{semantic decision domain} $\mathbb{D}_i^s = \{d_{i,1}, \ldots, d_{i,l}, d_{i,\bot}\}$; decision domains are pairwise disjoint. Let $D^s$ denote the set of all such variables specified by $\mathcal{DT}$.

A \emph{semantic strategy} $\sigma$ is an element of $\Omega = \prod_{i=1}^{|D^s|} \Delta(\mathbb{D}_i^s)$, assigning each $\mathcal{D}_i \in D^s$ a probability distribution $\sigma(\mathcal{D}_i) \in \Delta(\mathbb{D}_i^s)$ over its semantic decision domain, where $\Delta(\cdot)$ denotes the probability simplex. We write $\sigma(d)$ for the mass assigned to decision $d$, whenever $\mathcal{D}_i$ is clear from context. A strategy is deterministic if $\sigma(d)\in \{0,1\}$ for all $d$.

\paragraph{Utilities ($\mathcal{U}$).}
A utility $u \in \mathcal{U}$ is defined through a pair $(g_u, \mu_u)$, where $g_u$ is a ground atom called the \emph{utility goal} and $\mu_u \in \mathbb{R}$ is its \emph{utility value}.

\begin{example}[Weather]
\label{ex:declaration}
Consider the following simple DTLP taken from \cite{van2010dtproblog}, where an agent decides whether to take an umbrella or wear a raincoat under uncertain weather conditions.

{\small\upshape
\smallskip
\noindent$\mathcal{T: }$
$0.3::\texttt{rain}. \quad 0.5::\texttt{wind}.$\\
$\texttt{broken\_umbrella} \leftarrow \texttt{umbrella}, \texttt{rain}, \texttt{wind}.$\\
$\texttt{dry} \leftarrow \texttt{rain}, \texttt{raincoat}. \quad \texttt{dry} \leftarrow  not(\texttt{rain}).$\\
$\texttt{dry} \leftarrow \texttt{rain}, \texttt{umbrella}, not(\texttt{broken\_umbrella}).$

\smallskip
\noindent$\mathcal{V: }$
$?::\texttt{umbrella}. \quad ?::\texttt{raincoat}.$

\smallskip
\noindent$\mathcal{U: }$
$(\texttt{umbrella},-2). \quad (\texttt{dry},60).$\\
$(\texttt{broken\_umbrella},-40). \quad (\texttt{raincoat},-20).$
}

Hereafter, for brevity $\texttt{um}\equiv\texttt{umbrella}$, $\texttt{rc}\equiv\texttt{raincoat}$, and $\texttt{bk\_um}\equiv\texttt{broken\_umbrella}$.
\end{example}

\subsection{DTLP Problem Setting}
Given a DTLP $\mathcal{DT}$, the total expected utility (EU) of $\mathcal{DT}$ under a strategy $\sigma$ is
\begin{equation}
\label{eu}
\EU(\sigma \mid \mathcal{DT})=\sum_{u\in\mathcal{U}} \mu_u \cdot \Pr(g_u \mid \sigma,\mathcal{DT}),
\end{equation}
where $\Pr(g_u \mid \sigma, \mathcal{DT})$ is given by~\eqref{query_prob}: under a fixed $\sigma$, decision clauses become regular ADs, reducing $\mathcal{DT}$ to a PLP on which the probabilistic inference is well-defined. An $\EU$ computation on Example~\ref{ex:declaration} is given in Appendix A.

Following the \emph{maximum expected utility (MEU)}  principle, we want to find an optimal strategy $\sigma^\star$ such that
\begin{equation}
\label{meu}
\sigma^\star \in \arg\max_{\sigma \in \Omega} \EU(\sigma \mid \mathcal{DT}).
\end{equation}


\section{DTLP MEU Problem Reformulation via Knowledge Compilation}
\label{sec:kc}
The key difference between DTLPAC and existing DTLP solvers is that it reformulates the MEU problem~\eqref{meu} as an optimization problem over a multi-affine function, i.e., a polynomial in which each variable appears with degree at most one.
Multi-affineness is the structural property that underpins the rest of the paper, shaping both DTLPAC's KC pipeline and the subsequent gradient-based strategy optimization. The reformulation is established by the following proposition.

\begin{proposition}[MEU Problem Reformulation]
\label{prop:multiaffine-reformulation}
Given a DTLP $\mathcal{DT}$, there exists a multi-affine function $F:\Omega \rightarrow \mathbb{R}$ such that, for every strategy $\sigma \in \Omega$:
\begin{equation}
\label{eq:function}
 F(\sigma)=\EU(\sigma \mid \mathcal{DT}).
\end{equation}
Moreover, in every monomial of $F$, at most one factor $\sigma(d)$ with $d \in \mathbb{D}_i^s$ appears for each semantic decision domain $\mathbb{D}_i^s$.
\end{proposition}
The proof of Prop.~\ref{prop:multiaffine-reformulation} is given in the appendix, as are the proofs of the corollary and propositions that follow.

\begin{corollary}[Existence of an Optimal Deterministic Strategy]
\label{cor:binary-optimum}
There exists an optimal deterministic strategy $\sigma^\star_b \in \arg\max_{\sigma \in \Omega} F(\sigma)$.
\end{corollary}

We compile $F$ via a utility-specific KC pipeline, divided into two phases: phase \uppercase\expandafter{\romannumeral 1} compiles and combines the logical proof structure of each utility goal; phase \uppercase\expandafter{\romannumeral 2} incorporates the numerical values (AD probabilities and utility values) into the compiled proof structure, yielding an AC that represents $F$ compactly via structure sharing and supports evaluation and differentiation in time linear in its size~\cite{darwiche2003differential}.
An AC is a rooted, directed acyclic graph whose internal nodes are additions or multiplications and whose leaves are numeric constants or variables. Its \textit{size} $|\mathrm{AC}|$ is measured by the number of its edges. The following subsections detail the KC pipeline and the AC evaluation and differentiation methods.

\subsection{KC Phase \uppercase\expandafter{\romannumeral 1}: Logical Proof Structure Compilation}
Inspired by Van den Broeck et al.~\shortcite{van2010dtproblog}, we compile the disjunction of proofs of each utility goal $g_u$ into an \textit{ordered} binary decision diagram (BDD)~\cite{bryant1986graph}---a graphical representation of Boolean formulas---over the random and decision variables specified by $\mathcal{DT}$ under a fixed variable order. A truth-value assignment on the decision variables fixes a deterministic strategy, under which $\mathcal{DT}$ reduces to a PLP (cf. Sec.~\ref{sec:background}); the remaining random variable assignment then fixes a possible world of that PLP, fully determining the satisfiability of $g_u$. Such BDD compilation is supported by many PLP systems; we adopt PITA~\cite{riguzzi2011pita} for its efficient incremental compilation approach.

Because $\mathcal{DT}$ may contain multiple utility goals, compiling each $g_u$ as a standalone BDD would forgo substantial node sharing. We consider a \emph{multi-root BDD}: a directed acyclic graph with a set of distinguished roots, one for each utility goal $g_u$, in which the corresponding BDDs share internal nodes.
To determine whether a Boolean assignment to the BDD's variables satisfies a utility goal, one descends from the corresponding root along its unique outgoing edge. At each internal node, one follows the high edge if the Boolean variable labeling the node is true, and the low edge otherwise. Low edges and the root's outgoing edge may be complemented; following a complemented edge flips the running complementation polarity, initially uncomplemented at root. The assignment satisfies the utility goal iff the traversal reaches the terminal $1$-node with uncomplemented polarity.

\begin{figure}[t]
\centering
\scalebox{0.8}{\includegraphics[width=\columnwidth]{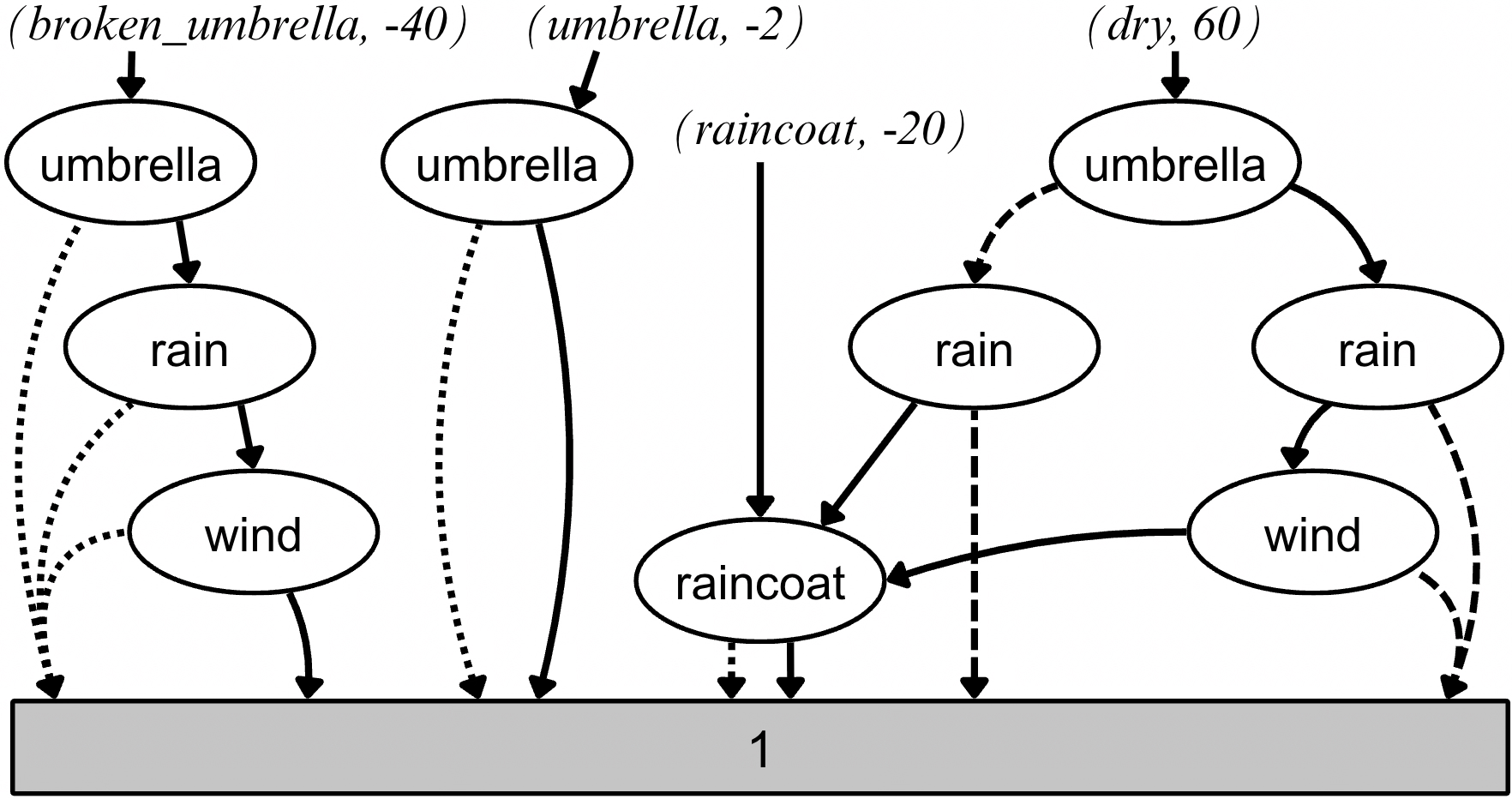}}
\caption{Shared multi-root BDD of Example~\ref{ex:declaration}, with roots annotated by their utility pair. High edges are drawn solid; low edges are drawn dashed if uncomplemented and dotted if complemented. The variable order is $\texttt{um} \prec \texttt{rain} \prec \texttt{wind} \prec \texttt{rc}$.}
\label{fig:mrbdd}
\end{figure}

Figure~\ref{fig:mrbdd} shows the multi-root BDD of Example~\ref{ex:declaration} with node sharing between BDDs rooted at \texttt{dry} and \texttt{rc}.

\subsection{Multi-valued Variable Handling}
In a DTLP, a ground multi-head AD (resp.\ decision) clause specifies a multi-valued random (resp.\ decision) variable.
However, BDDs are limited to binary variables.
We therefore generate a set of binary variables to encode each multi-valued variable as in~\cite{shterionov2015most}\footnote{The same encoding principle applies to random variables, which are treated as fixed parameters in $F$. Example~\ref{ex:declaration} requires no encoding as it only specifies binary variables.}: for each decision variable $\mathcal{D}_i$ with semantic decision domain $\mathbb{D}_i^s=\{d_{i,1}, \ldots, d_{i,l}, d_{i,\bot}\}$, its associated \textit{raw} (low-level) binary variables constitute a raw decision block $D_i^r=(X_{i,1}, \ldots, X_{i,l})$, such that $\mathcal{D}_i=d_{i,j}$ iff $X_{i,j}=1$ and $X_{i,k}=0$ for all $k < j$; the null decision $d_{i,\bot}$ is chosen iff all variables in $D_i^r$ take $0$.

Let $D^r$ be the collection of all raw decision variables. 
Whenever the context is clear, we also use $\sigma$ to denote a \emph{raw strategy}, i.e., an element of $[0,1]^{|D^r|}$ assigning each $X_{i,j}\in D^r$ a value $\sigma(X_{i,j})$ in $[0,1]$. For readability, we write $\sigma(X_{i,j})$ as $x_{i,j}$ and $\sigma(d)$ as $d$.
Since the KC pipeline operates over the raw binary variables, we next relate raw and semantic strategies via the following raw-to-semantic translation.


\paragraph{Raw-to-Semantic Strategy Translation.}
For each raw decision block $D_i^r$, let $\mathbf{x}_i = (x_{i,1},\ldots,x_{i,l})$ denote a raw strategy assignment on $D_i^r$. The \emph{raw-to-semantic translation} $\Phi_i$ maps $\mathbf{x}_i$ to $(d_{i,1},\ldots,d_{i,l},d_{i,\bot})$, where, for $j=1,\ldots,l$,
\begin{equation}
\label{eq:rs}
d_{i,j} = x_{i,j}\prod_{k<j}(1-x_{i,k}), \qquad d_{i,\bot} = \prod_{k=1}^{l}(1-x_{i,k}).
\end{equation}
A desirable property of the expected utility function $F$~\eqref{eq:function} is that it stays multi-affine after the above translation for the KC pipeline. This is guaranteed by the following proposition.

\begin{proposition}
\label{prop:multiaffine-raw}
Expressed in raw strategy space via~\eqref{eq:rs}, the expected utility function $F$~\eqref{eq:function} is multi-affine in the raw decision variables $D^r$.
\end{proposition}

\subsection{KC Phase \uppercase\expandafter{\romannumeral 2}: Arithmetic Circuit Translation}
The multi-root BDD captures the proof structure underlying $F$~\eqref{eq:function}. By incorporating the AD probabilities and utility values, we translate the multi-root BDD into an AC representing $F$ in raw strategy space. Such an AC encoding is possible because $F$ is a (multi-affine) polynomial in $D^r$ (cf. Prop.~\ref{prop:multiaffine-raw}).

The recursive translation function $T$ is shown in Algorithm~\ref{alg:bdd-to-ac}, where $comp(n,n')=1$ iff the edge from BDD node $n$ to $n'$ is complemented, and $0$ otherwise. The functions $\textsc{Const}$, $\textsc{Mul}$, and $\textsc{Add}$ generate constant, multiplication ($\times$), and addition ($+$) AC nodes, with standard arithmetic simplifications (e.g., constant folding) and hash-consing of structurally identical AC nodes. The memoization table $\mathcal{M}$ ensures each $(n,\mathit{cp})$ pair is translated once.
When translating a BDD node representing a (binary) random variable $X$, $X$ is replaced by its fixed probability parameter (via $\textsc{Const}$); for a decision variable, $X$ remains symbolic.

\begin{algorithm}[t]
\small
\caption{BDD-to-AC Translation Function $T$.}
\label{alg:bdd-to-ac}
\KwInput{BDD node $n$, complementation polarity $\mathit{cp}$ ($0$=uncomplemented, $1$=complemented)}
\KwOutput{AC (sub-)circuit}
\KwData{Memoization table $\mathcal{M}$ keyed on $(n,\mathit{cp})$}
\lIf{$(n,\mathit{cp}) \in \mathcal{M}$}{\Return $\mathcal{M}[(n,\mathit{cp})]$}
\lIf{$n$ is the terminal 1-node}{
    $s \gets \textsc{Const}(1-\mathit{cp})$
}
\uElseIf{$n$ is a root node}{
    Let $n_o$ be the unique child of $n$\; $\mathit{cp}_o \gets \mathit{cp} \oplus comp(n,n_o)$;
    $s \gets T(n_o, \mathit{cp}_o)$\;
}
\Else{
    Let $X$ be the binary variable labeling $n$\;
    \lIf{$X$ is a random variable}{$X\gets \textsc{Const}(\Pr(X=1))$}
    Let $n_h$ and $n_\ell$ be the high and low children of $n$\;
    Let $\mathit{cp}_h \gets \mathit{cp}$ and $\mathit{cp}_\ell \gets \mathit{cp} \oplus comp(n,n_\ell)$\;
    $s \gets \textsc{Add}\bigl(\textsc{Mul}(X, T(n_h,\mathit{cp}_h)),$\;
    \qquad\qquad$\textsc{Mul}(1-X, T(n_\ell,\mathit{cp}_\ell))\bigr)$ \label{line:bddac}\;
}
$\mathcal{M}[(n,\mathit{cp})] \gets s$; \Return $s$\;
\end{algorithm}

\begin{figure}[t]
\centering
\scalebox{0.8}{
    \includegraphics[width=\columnwidth]{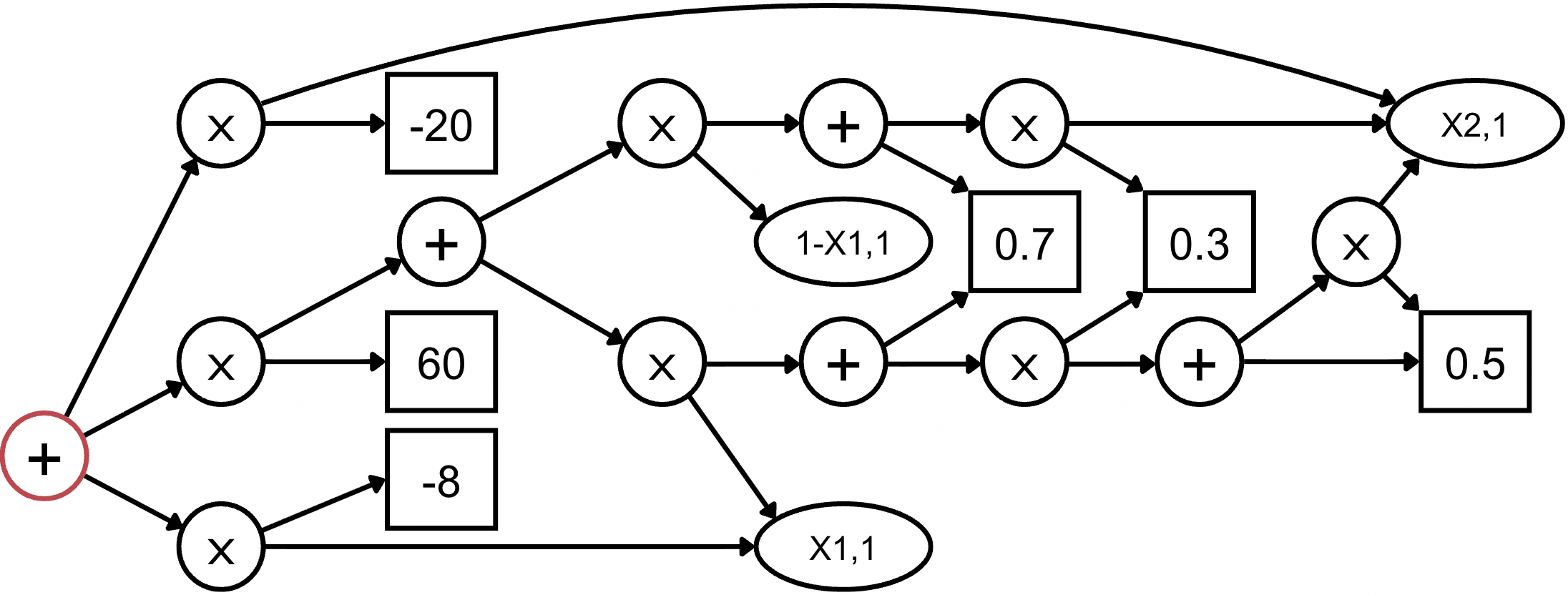}
}
\caption{Simplified AC translated from the multi-root BDD shown in Figure~\ref{fig:mrbdd}. The root node $r$ is outlined in red.}
\label{fig:ac}
\end{figure}

By construction, $T(g_u,0)$ evaluated at a raw strategy $\mathbf{x}$ on $D^r$ equals $\Pr(g_u \mid \mathbf{x}, \mathcal{DT})$. Therefore, the final AC representing $F$ is $\sum_{u\in\mathcal{U}} \mu_u \times T(g_u, 0)$ [cf.~\eqref{eu}]. We call $r$ the root of the final AC. Figure~\ref{fig:ac} shows the AC translated from the multi-root BDD in Figure~\ref{fig:mrbdd}, where $X_{1,1}$ and $X_{2,1}$ are the raw decision variables of the decisions \texttt{um} and \texttt{rc}, respectively.

\subsection{Arithmetic Circuit Evaluation and Differentiation}

According to Darwiche~\shortcite{darwiche2003differential}, the value $v(n)$ of every AC node $n$ and its node derivative $\partial v(r) / \partial v(n)$ can be obtained by two linear-time passes over the AC.
We refer to the leaf-to-root evaluation pass as the \textit{forward pass}, and to the root-to-leaf differentiation pass as the \textit{backward pass}. Given a raw strategy assignment $\mathbf{x}$ on $D^r$, these two passes yield the value $F(\mathbf{x})$ and the \emph{raw gradients}, i.e., the partial derivatives of $F$ with respect to all raw decision variables $X_{i,j}$, both of which are needed for the strategy optimization in the next section.

\paragraph{Forward Evaluation.}
Given a raw strategy assignment $\mathbf{x}$, we compute, for each AC node $n$, its value $v(n)$ in a forward pass.
The value at the root $v(r)$ is then exactly $F(\mathbf{x})$.

\paragraph{Backward Differentiation.}
Let $\delta(n)=\partial v(r) / \partial v(n)$ denote the node derivative of $n$. The backward pass starts from the root $r$, with $\delta(r)=1$. For any non-root node $n$ with parent set $\mathrm{Pa}(n)$, the chain rule gives
\begin{equation*}
\delta(n)=\sum_{p \in \mathrm{Pa}(n)}\delta(p)\frac{\partial v(p)}{\partial v(n)}.
\end{equation*}
Each child $c$ of an addition node $p^+$ receives $\delta(p^{+})$ since $\partial v(p^+) / \partial v(c) = 1$. For a multiplication node $p^{\times}$, each child $c$ receives $\delta(p^{\times})\prod_{c' \neq c} v(c')$, where $c'$ ranges over the other children of $p^{\times}$. Hence, a parent-before-child AC traversal can compute all node derivatives $\delta(n)$ in one backward pass, once the forward pass has computed all node values.

However, the backward pass yields the node derivatives $\delta(n)$, not the \emph{raw gradients}. To obtain the latter, let $\delta_{i,j}^{+}$ and $\delta_{i,j}^{-}$ denote the node derivatives of the leaves labeled $X_{i,j}$ and $1-X_{i,j}$, respectively (if present, cf. Algorithm~\ref{alg:bdd-to-ac}). Since $F$ is multi-affine in $x_{i,j}$ (cf. Prop.~\ref{prop:multiaffine-raw}), we have $\partial F / \partial x_{i,j}=\delta_{i,j}^{+}-\delta_{i,j}^{-}$, with a missing leaf contributing 0.

\section{Solving the Reformulated DTLP Problem}
\label{sec:solving}
Given the AC representation of $F$ over the raw decision variables and an efficient way to evaluate its raw gradients,
one might consider applying a standard gradient-based optimizer
directly.
However, we argue that the encoding of raw decision variables creates a biased optimization geometry, making raw strategy space ill-suited for optimization.

\subsection{Optimizing in Semantic vs. Raw Strategy Space} 
The raw-to-semantic translation~\eqref{eq:rs} is asymmetric: early raw coordinates (e.g., $x_{i,1}$) have a larger influence on the semantic mass than later ones, whose influence is scaled down by the cumulative $(1-x_{i,k})$ factors. Therefore, optimizing in raw strategy space has two drawbacks: (\textit{i})~a uniformly random initialization in raw strategy space induces a biased semantic distribution; (\textit{ii})~equal-sized updates in different raw coordinates need not have comparable utility effects. We show in Sec.~\ref{sec:experiments} that merely reordering the decision atoms inside decision clauses can destabilize raw strategy space optimization.

Therefore, DTLPAC optimizes in semantic strategy space (with random restarts).
For each decision variable $\mathcal{D}_i$, we initialize $\sigma(\mathcal{D}_i)\in\Delta(\mathbb{D}_i^s)$ by sampling from a symmetric Dirichlet distribution. At each iteration, the semantic coordinates are translated into the corresponding raw coordinates by the semantic-to-raw translation $\Phi_i^{-1}:\Delta(\mathbb{D}_i^s)\to [0,1]^l$:
\begin{equation*}
x_{i,j} = \frac{d_{i,j}}{1-\sum_{k<j} d_{i,k}} \qquad (j=1,\ldots,l),
\end{equation*}
with $x_{i,j}=0$ by convention if the denominator is zero. This way, the AC can be evaluated and differentiated. However, the raw gradients returned by AC differentiation are only intermediate quantities. Fortunately, they can be efficiently converted into \emph{semantic gradients}, i.e., derivatives of $F$ with respect to the semantic coordinates $d$.

\begin{proposition}[Semantic Gradients from Raw Gradients]
\label{prop:semantic-gradient}
By the multi-affineness of $F$ (Props.~\ref{prop:multiaffine-reformulation} and~\ref{prop:multiaffine-raw}), all semantic gradients can be recovered from the value and raw gradients of $F$ in $O(|D^r|)$ additional time. Since the latter take one forward and one backward AC pass and $|D^r|\le|\mathrm{AC}|$, the total semantic gradient computation takes $O(|\mathrm{AC}|)$ time.
\end{proposition}

The recovery proceeds by a linear sweep over raw decision blocks. For each block with assignment $(x_1,\ldots,x_i,\ldots,x_l)$ (omitting the block index), let $h_i = \partial F/\partial x_i$ be the raw gradients and $Q_i = \partial F/\partial d_i$ be the corresponding semantic gradients. Let $\Delta_i = h_i / P_i$ with $P_1 = 1$ and $P_i = \prod_{k<i}(1-x_k)$ for $i \geq 2$.\footnote{We assume that all $P_{i}$ are non-zero during gradient updates.} From $S_1 = F(\mathbf{x})$, the recurrence
\begin{equation*}
S_{i+1}=S_i-x_i\Delta_i,\quad
Q_i=S_i+(1-x_i)\Delta_i \quad (i=1,\ldots,l)
\end{equation*}
recovers $Q_1,\ldots,Q_l$, with $Q_\bot = S_{l+1}$. The derivation is shown in the proof of Prop.~\ref{prop:semantic-gradient} in Appendix E.

\subsection{Optimization Implementation}
DTLPAC optimizes in two stages, which are detailed below.

\paragraph{Exponentiated Gradient Ascent.}
To stay on the simplex, we apply exponentiated gradient ascent on each semantic decision domain $\mathbb{D}^s$~\cite{kivinen1997exponentiated}. Let $Q_1,\ldots,Q_{|\mathbb{D}^s|}$ be the corresponding semantic gradients. For each $d_i \in \mathbb{D}^s$, its update is (with $\eta$ the step size)
\begin{equation*}
d_i'=\frac{d_i\exp(\eta Q_i)}
{\sum_{d_k \in \mathbb{D}^s} d_k\exp(\eta Q_k)}.
\end{equation*}

\paragraph{Polishing.}
By Corollary~\ref{cor:binary-optimum}, $\mathcal{DT}$ admits an optimal deterministic strategy, yet exponentiated gradient ascent stays in the simplex interior. We therefore add a polish stage. For one semantic decision domain, each deterministic candidate sets one decision $d$ to 1 and the rest to 0. Fixing all other domains, we evaluate and commit the candidate with the largest improvement in $F$, if any. We sweep all domains in a predefined order, repeating until no domain improves, yielding a locally optimal deterministic strategy. One sweep costs more than one gradient ascent iteration: $O((\sum_i |\mathbb{D}_i^s|) \cdot |\mathrm{AC}|)$ vs. $O(|\mathrm{AC}|)$. With sufficient prior gradient ascent iterations, polishing typically converges rapidly, as we show in Sec.~\ref{sec:experiments}.

\section{Partial Knowledge Compilation}
\label{sec:pkc}
Building the exact expected uility objective $F$~\eqref{eq:function} becomes intractable for large DTLPs.
One prominent optimization targets KC.
The idea is to consider, for each query, only top-$k$ proofs that contribute the most to its probability, where $k$ is a user-provided budget to control the scalability-accuracy trade-off.
This is known as the $k$-best search~\cite{kimmig2008efficient}, which we now extend to DTLP.

For each utility goal, we conduct a \emph{best-first branch-and-bound} search, inspired by the iterative deepening search proposed in \cite{de2007problog}. The search is ordered by each proof's \textit{running probability} ($rp$)---the product of head weights selected along the proof. At each step, the proof with the highest $rp$ is considered: if complete, it is retained in the $k$-best set; if partial, it is expanded into child proofs by resolving its next positive goal via SLD-resolution\footnote{SLD-resolution terminates by the assumed acyclicity of $\mathcal{T}$.}~\cite{lloyd1987foundations}. 

Algorithm~\ref{alg:partial-compilation} summarizes our $k$-best search. Up to $k$ complete proofs of each utility goal are collected in a DNF (Disjunctive Normal Form) formula. The resulting DNFs are then compiled into a multi-root BDD after multi-valued variable handling (cf. Sec.~\ref{sec:kc}). The expansion step (line~\ref{line:expansion} of Algorithm~\ref{alg:partial-compilation}) requires special handling for encountered decisions and negative literals, which we detail next.

\begin{algorithm}[t]
\caption{DTLP $k$-best Compilation.}
\small
\label{alg:partial-compilation}
\KwInput{$\mathcal{DT}$; utility goal $g$; $k$}
\KwOutput{DNF $\Phi_g=pr_1 \lor pr_2 \lor \cdots$}

$k$-best set of complete proofs $\mathcal{E}\gets\emptyset$\;
Proof set
$\mathcal{S}\gets\{g\}$ ordered by decreasing $rp$\;
\While{$\mathcal{S}\neq\emptyset$}{
    pop top proof $s$ from $\mathcal{S}$\;
    \lIf{$s$ is complete}{$\mathcal{E}\gets\mathcal{E}\cup\{s\}$}
    \lIf{$|\mathcal{E}|=k$}{\textbf{break}}
    \ForEach{one-step expansion $s'$ of $s$ in $\mathcal{DT}$\label{line:expansion}}{
    push $s'$ onto $\mathcal{S}$\;
}
}
\Return $\Phi_g$ as the disjunction of the proofs in $\mathcal{E}$\;
\end{algorithm}

\paragraph{Neutral Decisions.} A proof's probability depends on the strategy assignment over the raw decision variables involved.
We set the weight of each decision variable and its negation to 1, so they remain neutral during KC.
This may affect the quality of the proofs found by $k$-best, since an arbitrary strategy typically supports only a subset of the proofs.
Nonetheless, we preserve a lower bound on the probability of each utility goal, regardless of the strategy taken.
However, since $EU=\sum_{u\in\mathcal{U}} \mu_u \cdot \Pr(g_u \mid \sigma, \mathcal{DT})$ is a \emph{signed} sum, every $\mu_u < 0$ flips its per-goal probability lower bound into an upper bound on its contribution, so the resulting sum mixes lower- and upper-bound terms and provides no directional bound on the (maximum) expected utility.

\paragraph{Negation Handling.}
During partial proof expansion, $k$-best handles a negative literal $not(l)$ by performing a sub-search for $l$. First, all complete proofs of $l$ are collected in its \textit{support set}, as in \cite{bragaglia2010approximate}. Second, $not(l)$ is resolved by \textit{counter-choice sets}: alternative head choices that refute every proof in $l$'s support set. 
The support set must be enumerated exhaustively: an omitted proof of $l$ may escape every counter-choice set, leading to an overestimate of $\Pr(not(l))$. This exhaustiveness requirement is the dominant cost for DTLPs where negated literals open a large proof search space, which we demonstrate in Sec.~\ref{sec:experiments}.

\begin{example}
For the utility goal $(dry,60)$ in Example~\ref{ex:declaration} with $k=2$, the $k$-best search first retains $not(rain)$ ($rp=0.7$) and $rain \land rc$ ($rp=0.3$), reaching $k$ complete proofs. The remaining branch $dry \leftarrow rain, um, not(bk\_um)$, with $rp \leq 0.3$ from $rain$'s weight alone, is left unexpanded.
\end{example}

\section{Comparison with Existing DTLP solvers}
\label{sec:rw}
Solving DTLPs via KC has so far followed two approaches: compiling the utility-specific proof structure or the full decision theory.
DTProbLog~\cite{van2010dtproblog} exemplifies the former: like DTLPAC, it compiles proofs of utility goals into BDDs, but it then builds an algebraic decision diagram (ADD)~\cite{DBLP:journals/fmsd/BaharFGHMPS97} that exhaustively maps each deterministic strategy to its utility, so the size of the ADD can grow exponentially with the number of decision variables. In contrast, DTLPAC translates these BDDs into an AC that represents the expected utility objective, with decisions as leaf variables. The approximate variant of DTProbLog, DTProbLog\textsubscript{lc}, relies on a greedy first-improvement local search over purely deterministic strategies, which bears some resemblance to DTLPAC's polish stage applied in isolation, without the prior gradient ascent iterations.

AMC~\cite{derkinderen2020algebraic} and aspmc~\cite{eiter2024aspmc} follow the latter line, compiling into sentential decision diagrams (SDD)~\cite{darwiche2011sdd} and d-DNNFs \cite{darwiche2001decomposable}, respectively, for second-level algebraic model counting (2AMC)~\cite{kiesel2022efficient}.
2AMC mandates circuits in which decision nodes precede the rest in variable order, causing circuit blow-up; an unconstrained gradient-based variant, AMC-u, is proposed by Derkinderen and De Raedt~\shortcite{derkinderen2020algebraic}, yet its gradient extraction requires one circuit evaluation per decision variable: $O(|D|\cdot|C|)$ per iteration, where $|D|$ is the number of decision variables and $|C|$ is the circuit size. Moreover, AMC-u's gradient ascent ignores the distorted optimization geometry caused by multi-valued decision variable handling (cf. Sec.~\ref{sec:solving}).
In contrast, DTLPAC compiles an exact or approximate expected utility objective without any ordering constraint, retrieves all gradients in $O(|C|)$ time, and optimizes in the unbiased semantic strategy space.



\section{Experimental Evaluation}
\label{sec:experiments}
We evaluate the two variants of DTLPAC, namely DTLPAC\textsubscript{ec} (exact compilation) and DTLPAC\textsubscript{$k$-best} (partial compilation), against the existing solvers discussed in Sec.~\ref{sec:rw}: the exact solvers DTProbLog\footnote{Re-implemented in PITA, as the original code for handling ADDs is lost (personal communication with the ProbLog team).} and aspmc, and the approximate solvers DTProbLog\textsubscript{lc} and AMC-u. We omit the exact AMC solver, as it follows the same 2AMC approach as aspmc.

\begin{figure}[t]
\centering
\scalebox{0.8}{\includegraphics[width=\columnwidth]{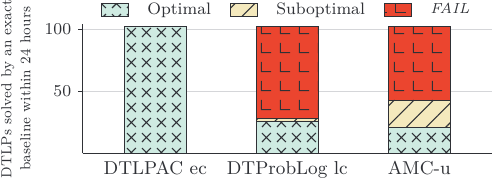}}
\caption{Strategy optimality comparisons. \textit{\scriptsize{FAIL}}: no solution within one hour. Hyperparameters are given in Appendix G.}
\label{fig:optimality}
\end{figure}

\begin{figure*}
\centering
\scalebox{0.95}{\includegraphics[width=\textwidth]{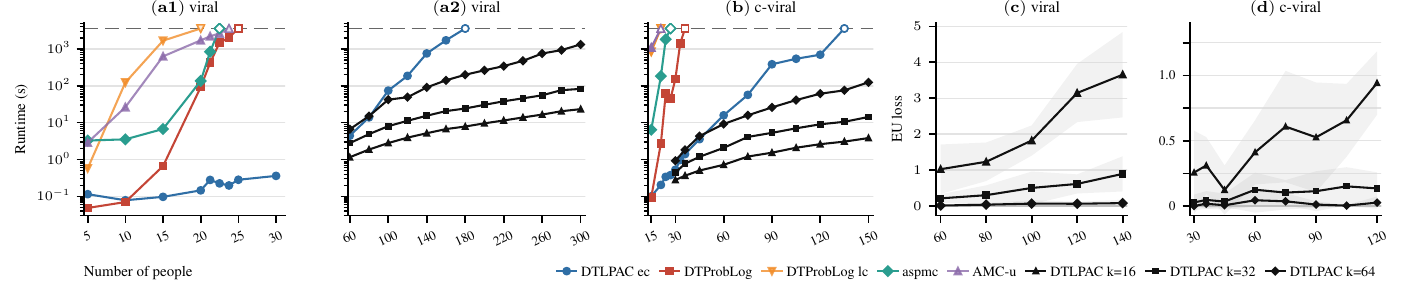}}
\caption{Mean total runtime and $k$-best approximation-quality comparisons on (c-)viral. Shaded bands in (\textbf{c}) and (\textbf{d}) show $\pm 1$ standard deviation. Hyperparameters are in Appendix G.}
\label{fig:viral}
\end{figure*}

\begin{table}[b]
\centering
\setlength{\tabcolsep}{3.4pt}
\setlength{\aboverulesep}{0.2ex}\setlength{\belowrulesep}{0.4ex}
\small
\begin{tabular}{lrrrrrr}
\toprule
& \multicolumn{3}{c}{\emph{viral:} $n=10$} & \multicolumn{3}{c}{\emph{viral:} $n=20$} \\
\cmidrule(lr){2-4} \cmidrule(lr){5-7}
Method & CT (s) & CS & ST (s) & CT (s) & CS & ST (s) \\
\midrule
DTLPAC$_{\text{ec}}$ & 0.02 & 1\,062 & 0.008 & 0.05 & 3\,144 & 0.03 \\
aspmc & 0.04 & 20\,430 & 0.12 & 23.8 & 21\,782\,107 & 108 \\
AMC-u & 0.02 & 29\,549 & 26.3 & 0.61 & 1\,449\,402 & 1\,241.9 \\
DTProbLog & 0.002 & 1\,925 & 0.02 & 0.04 & 1\,784 & 92.2 \\
DTProbLog\textsubscript{lc} & 4.96 & 5\,138 & 117.2 & \multicolumn{3}{c}{\textit{\scriptsize FAIL}} \\
\bottomrule
\end{tabular}
\caption{Mean compilation time (CT), compiled circuit size (CS), and solve time (ST) comparisons on viral. CS is backend-specific (cf.\ Sec.~\ref{sec:rw}). \textit{\scriptsize FAIL}: no instance solved within one hour. Hyperparameters are given in Appendix G.}
\label{tab:q2-breakdown}
\end{table}

\begin{table*}[t]
\centering
\setlength{\aboverulesep}{0pt}\setlength{\belowrulesep}{1pt}
\small
\resizebox{\textwidth}{!}{%
\begin{tabular}{l*{4}{rrr}|rrr}
\toprule
 & \multicolumn{3}{c}{\textsc{Asia}}
 & \multicolumn{3}{c}{\textsc{Child}}
 & \multicolumn{3}{c}{\textsc{Alarm}}
 & \multicolumn{3}{c|}{\textsc{Win95pts}}
 & \multicolumn{3}{c}{EU loss} \\
\cmidrule(lr){2-4}
\cmidrule(lr){5-7}
\cmidrule(lr){8-10}
\cmidrule(lr){11-13}
\cmidrule(lr){14-16}
Method
& CT (s) & CS & ST (s)
& CT (s) & CS & ST (s)
& CT (s) & CS & ST (s)
& CT (s) & CS & ST (s)
& Asia & Child & Alarm \\
\midrule
aspmc
& 0.02 & 735 & 0.006
& 2.91 & 1\,120\,987 & 6.3
& \multicolumn{3}{c}{\textit{\scriptsize FAIL}}
& \multicolumn{3}{c|}{\textit{\scriptsize FAIL}}
& -- & -- & -- \\
AMC-u
& 0.002 & 1\,632 & 1.5
& \multicolumn{3}{c}{\textit{\scriptsize FAIL}}
& \multicolumn{3}{c}{\textit{\scriptsize FAIL}}
& \multicolumn{3}{c|}{\textit{\scriptsize FAIL}}
& -- & -- & -- \\
DTProbLog
& 0.0001 & 137 & 0.0001
& 0.72 & 41\,285 & 202.1
& \multicolumn{3}{c}{\textit{\scriptsize FAIL}}
& \multicolumn{3}{c|}{\textit{\scriptsize FAIL}}
& -- & -- & -- \\
DTProbLog\textsubscript{lc}
& 0.002 & 116 & 0.001
& \multicolumn{3}{c}{\textit{\scriptsize FAIL}}
& \multicolumn{3}{c}{\textit{\scriptsize FAIL}}
& \multicolumn{3}{c|}{\textit{\scriptsize FAIL}}
& -- & -- & -- \\
\midrule
DTLPAC$_{\mathrm{ec}}$
& 0.01 & 90 & 0.0002
& 0.72 & 33\,861 & 0.28
& 2\,529.4 & 35\,692 & 0.19
& 2.15 & 5\,351 & 0.06
& -- & -- & -- \\
DTLPAC$_{k=32}$
& 0.03 & 92 & 0.0002
& 1.96 & 4\,088 & 0.02
& 14.2 & 5\,022 & 0.01
& \multicolumn{3}{c|}{\textit{\scriptsize FAIL}}
& 0 & 1.01 & 7.92 \\
DTLPAC$_{k=64}$
& 0.03 & 95 & 0.0003
& 2.74 & 8\,000 & 0.05
& 20.4 & 5\,358 & 0.01
& \multicolumn{3}{c|}{\textit{\scriptsize FAIL}}
& 0 & 0.41 & 3.64 \\
\bottomrule
\end{tabular}%
}
\caption{Mean compilation time (CT), compiled size (CS), solve time (ST), and $k$-best approximation-quality
comparisons on bn. \textit{\scriptsize FAIL}: no instance solved within one hour.
Hyperparameters are in Appendix G.}
\label{tab:bn-breakdown}
\end{table*}

\paragraph{Datasets.} We consider two benchmark DTLP families taken or adapted from the literature: (\textit{i}) the viral-marketing problem (\textit{viral})~\cite{domingos2001mining} used in~\cite{van2010dtproblog}, and its constrained variant \textit{c-viral}, with increasing number of people; (\textit{ii}) DTLPs generated from BNs (\textit{bn}) used in~\cite{derkinderen2020algebraic}, instantiated on four known BNs of varying sizes~\cite{bnlearn}: Asia (8 nodes)~\cite{lauritzen1988local}, Child (20 nodes)~\cite{spiegelhalter1992learning}, Alarm (37 nodes)~\cite{beinlich1989alarm}, and Win95pts (76 nodes)~\cite{heckerman1995decision}. Benchmark setting details are in Appendix F.

\paragraph{Experimental Setup.}
We run our experimental evaluation on an M4 Pro chip with 48 GB of RAM. The gradient-driven solvers AMC-u and DTLPAC are run with 10 random restarts and up to 80 gradient iterations per restart. All runs use a one-hour timeout on one CPU. Further details are in Appendix G. 

We address the following research questions: \textbf{(Q1)} Does DTLPAC\textsubscript{ec} improve on the state of the art in terms of scalability and accuracy? \textbf{(Q2)} Does utility-specific compilation reduce circuit size and compilation time? \textbf{(Q3)} Does DTLPAC\textsubscript{$k$-best} deliver a controllable scalability-accuracy tradeoff? \textbf{(Q4)} How do semantic strategy space optimization and polishing contribute to DTLPAC?

\paragraph{(Q1)}
Figures~\ref{fig:viral}a1,b and Table~\ref{tab:bn-breakdown} report the mean runtime of DTLPAC\textsubscript{ec} and the baselines on (c-)viral and bn, respectively. We observe that DTLPAC\textsubscript{ec} scales substantially better than the baselines. We note, however, that DTLPAC\textsubscript{ec}'s compilation is slow on the probability-heavy Alarm: its DTLPs contain 725 binary random variables. Moreover, Table~\ref{tab:q2-breakdown} shows the superior gradient ascent efficiency of DTLPAC compared to AMC-u (cf.\ Sec.~\ref{sec:rw}), which is further amplified by the latter's larger circuit size; it also shows the high cost of DTProbLog\textsubscript{lc}'s local search over deterministic strategies.

Figure~\ref{fig:optimality} compares the optimality of the strategies computed by DTLPAC\textsubscript{ec} and the approximate baselines over the 102 (c-)viral and bn DTLPs that were solved by at least one exact baseline within 24 hours. DTLPAC\textsubscript{ec} is the only approximate solver that achieves 100\% optimality over these DTLPs, whereas DTProbLog\textsubscript{lc} and AMC-u achieve at most 25.4\% within one hour. These results answer Q1 positively.

\paragraph{(Q2)}
Tables~\ref{tab:q2-breakdown} and~\ref{tab:bn-breakdown} show that DTLPAC\textsubscript{ec} consistently produces much smaller compiled circuits than the AMC and aspmc baselines. Although the node counts are backend-specific, the trend is clear: compiling the utility-specific objective yields far smaller compiled circuits and thus better runtime behavior than compiling the full decision theory.

\paragraph{(Q3)}
Figure~\ref{fig:viral} (c, d) and Table~\ref{tab:bn-breakdown} report the mean EU loss of the strategy returned by DTLPAC\textsubscript{$k$-best} relative to that returned by DTLPAC\textsubscript{ec}, both evaluated exactly. Moreover, according to Table~\ref{tab:bn-breakdown}, DTLPAC\textsubscript{$k$-best} outperforms DTLPAC\textsubscript{ec} in runtime on the probability-heavy BN Alarm, by not expanding low-probability proofs. By contrast, it fails to complete on Win95pts, whose DTLPs contain 602 negated literals across 347 AD clauses: the resulting exhaustive support-set enumeration becomes the dominant cost (cf.\ Sec.~\ref{sec:pkc}). From these results, we conclude that DTLPAC\textsubscript{$k$-best} can deliver a controllable scalability-accuracy trade-off on DTLPs whose negated literals induce relatively small search spaces for support-set enumeration.

\paragraph{(Q4)}
We demonstrate the advantage of semantic over raw strategy space optimization through an ablation study on c-viral, with polishing disabled. We show that initializing in raw strategy space and reversing the order of the decision atoms inside decision clauses together cause the latter to lose up to 81.7\% of EU relative to the former, which is barely affected; details are in Appendix H. Finally, the polishing stage (cf.\ Sec.~\ref{sec:solving}) averaged $1.002$ sweeps per restart (\textit{min:} 1) over all DTLPAC runs. This shows that the prior gradient ascent typically ends near a locally optimal deterministic strategy, empirically confirming the rounding role of the polishing stage.

\section{Conclusion}
\label{sec:conclusion}
We present DTLPAC, a new approximate solver for one-shot DTLPs based on knowledge compilation and gradient-based optimization. DTLPAC compiles a DTLP's utility-specific objective under its multi-affine representation into an arithmetic circuit, amenable to efficient strategy optimization. We also present a $k$-best variant of DTLPAC that can handle large, probability-heavy DTLPs beyond the reach of exact compilation. We evaluate DTLPAC on two benchmark DTLP families. The empirical results
show that DTLPAC is often several orders of magnitude faster than existing DTLP solvers and more accurate than existing approximate ones, bringing DTLPs closer to real-world decision-making problems.
Future work will focus on extending DTLPAC to neuro-symbolic settings, such as DeepProbLog~\cite{manhaeve2018deepproblog}. Orthogonally, further partial knowledge compilation techniques merit investigation.

\appendix
\section*{Appendix}
\section{Expected Utility Computation of Example~1}
We compute the expected utility $\EU(\sigma \mid \mathcal{DT})$ using the weather DTLP of Example~1 for a representative deterministic strategy $\sigma$ with $\sigma(\texttt{um})=1, \sigma(\texttt{rc})=0$. Under this $\sigma$, each possible world $\omega$ is determined by the pair $(\texttt{rain},\texttt{wind})$, with $\Pr(\omega\mid\mathcal{T}) = \Pr(\texttt{rain})\cdot\Pr(\texttt{wind})$. Enumerating all four worlds:
\begin{center}
\small
\begin{tabular}{c|c|c|c}
$\omega:=(\texttt{rain},\texttt{wind})$ & $\Pr(\omega\mid\mathcal{T})$ & $\texttt{dry}$ & $\texttt{bk\_um}$ \\
\hline
(True,True) & $0.15$ & False & True \\
(True,False) & $0.15$ & True & False \\
(False,True) & $0.35$ & True & False \\
(False,False) & $0.35$ & True & False \\
\end{tabular}
\end{center}
By Equation~(1), $\Pr(\texttt{dry}\mid\sigma,\mathcal{DT})=0.15+2 \cdot0.35=0.85$ and $\Pr(\texttt{bk\_um}\mid\sigma,\mathcal{DT})=0.15$. Combined with $\Pr(\texttt{um}\mid\sigma,\mathcal{DT})=1$ and $\Pr(\texttt{rc}\mid\sigma,\mathcal{DT})=0$, Equation~(2) gives
$
\EU(\sigma\mid\mathcal{DT}) = 60\cdot0.85 - 40\cdot0.15 - 2\cdot1 - 20\cdot0 = 43,
$
which happens to be the highest among the four deterministic strategies, and also the optimal one ($\sigma^\star$).

\section{Proof of Proposition~1}
\begin{proof}
The proof is twofold. (1) First, we show that we can translate $\mathcal{DT}$ into an equivalent Bayesian decision network $\mathcal{N}_\mathcal{DT}$. (2) Second, we derive the multi-affine reformulation $F$ from $\mathcal{N}_\mathcal{DT}$ by leveraging the multi-linearity of BN inference.

\paragraph{(1) DTLP-to-BDN.}
According to Vennekens et al.~\shortcite{vennekens2004logic}, any acyclic, function-free PLP $\mathcal{T}$ can be translated into an equivalent BN $\mathcal{N}_\mathcal{T}$ after grounding, where each random variable induced by $\mathcal{T}$ corresponds to a random variable in $\mathcal{N}_\mathcal{T}$.

Briefly, the translation proceeds as follows: we start by associating a binary BN variable $A$ with each ground atom $a$ occurring in the finite grounding of $\mathcal{T}$. Then, for each ground AD clause $\mathcal{C}_i$ of the form
\begin{align*}
    \pi_{i,1}::h_{i,1}; \dots ; \pi_{i,l}::h_{i,l} \leftarrow{}& b_{i,1}, \dots, b_{i,p},\\
    & not(c_{i,1}), \dots, not(c_{i,q}),
\end{align*}
we add a random variable $Ch_i$ to $\mathcal{N}_\mathcal{T}$, taking values in $\{h_{i,1},\ldots,h_{i,l},\bot\}$. Its parents are $B_{i,1}, \dots, B_{i,p}, C_{i,1}, \dots, C_{i,q}$, where $B_{i,x}$ and $C_{i,y}$ denote the BN variables that correspond to the atoms $b_{i,x}$ and $c_{i,y}$, respectively. The conditional probability table (CPT) of $Ch_i$ is defined as follows: when all body literals are satisfied (i.e., $B_{i,x}=1$ for all $x$ and $C_{i,y}=0$ for all $y$), $Ch_i$ follows the distribution $\Pi_{i}=(\pi_{i,1},\dots,\pi_{i,l},1-\sum_{k=1}^{l}\pi_{i,k})$; otherwise, $Ch_i = \bot$ with probability $1$. 

Moreover, for each ground atom $h$ that appears at least once in the head of some ground AD clause, its associated BN variable $H$ is deterministic: its parents are exactly those $Ch_{i}$ variables such that $h$ appears in the head of $\mathcal{C}_i$, and $H=1$ iff some such $Ch_{i}$ takes value $h$, and $0$ otherwise.

To extend this construction to DTLP, we augment $\mathcal{N}_\mathcal{T}$ with $\mathcal{DT}$'s decision and utility nodes, yielding $\mathcal{N}_\mathcal{DT}$.
For each ground decision $\mathcal{DC}_i$, we add a decision variable $\mathcal{D}_i$ to $\mathcal{N}_\mathcal{DT}$ taking values in $\mathbb{D}_i^s$, whose distribution is determined by the underlying strategy $\sigma$. For each ground utility $(g_u,\mu_u)$, we add a binary utility variable $U_u$ to $\mathcal{N}_\mathcal{DT}$ whose parents are the BN variables (including decision variables) that may take value $g_u$. $U_u$'s CPT is deterministic: $U_u = 1$ iff some parent takes value $g_u$, and $0$ otherwise.

\paragraph{(2) BDN-to-Multi-Affine.}
Next, we extend Definition 1 of~\cite{darwiche2003differential}, establishing the multi-affine representation of a BN, to represent $\mathcal{N}_\mathcal{DT}$ in the form of a multi-affine function $F_{\mathcal{N}_\mathcal{DT}}$ in $\mathcal{N}_\mathcal{DT}$'s network parameters, by further considering decision and utility variables:

\begin{equation}
\label{multiaffine}
F_{\mathcal{N}_\mathcal{DT}} = \sum_{\mathbf{v}} \prod_{x \mathbf{p}\textit{ consistent with }\mathbf{v}} \lambda_{x} \theta_{x|\mathbf{p}},
\end{equation}
where the outer sum ranges over all complete variable instantiations in $\mathcal{N}_\mathcal{DT}$. For each complete instantiation $\mathbf{v}$, the inner product ranges over all instantiations $x$ of each $\mathcal{N}_\mathcal{DT}$ variable $X$ concatenated with the instantiations $\mathbf{p}$ of $X$'s parents $\mathrm{Pa}(X)$---that together are consistent with $\mathbf{v}$ (i.e., $\mathbf{v}$ assigns $X = x$ and $\mathrm{Pa}(X) = \mathbf{p}$). If $X$ is a random or utility variable, the network parameter $\theta_{x|\mathbf{p}}$ is the CPT entry $\Pr(X=x \mid \mathrm{Pa}(X)=\mathbf{p})$, a constant; else if $X = \mathcal{D}_i$ is a decision variable, $\theta_{x|\mathbf{p}} = \sigma(d)$ for $d \in \mathbb{D}_i^s$. $\lambda_{x} \in \{0,1\}$ is an indicator variable for value $x$.

The value of $F_{\mathcal{N}_\mathcal{DT}}$ at evidence $\mathbf{e}$ (i.e., a partial assignment to a subset of variables) under strategy $\sigma$, denoted by $F_{\mathcal{N}_\mathcal{DT}}(\mathbf{e}\mid\sigma)$, is the result of replacing each $\lambda_{x}$ with 0 if $\mathbf{e}$ or $\sigma$ assigns $X$ to a value other than $x$, and with 1 otherwise. From Darwiche~\shortcite{darwiche2003differential}, we have
\begin{equation*}
F_{\mathcal{N}_{\mathcal{DT}}}(\mathbf{e}\mid\sigma) = \Pr(\mathbf{e}\mid\sigma).
\end{equation*}
By construction, the evidence $U_u=1$ in $\mathcal{N}_{\mathcal{DT}}$ is equivalent to satisfaction of its corresponding utility goal $g_u$ in $\mathcal{DT}$. Hence $F_{\mathcal{N}_{\mathcal{DT}}}(U_u=1\mid\sigma)=\Pr(g_u\mid\sigma,\mathcal{DT})$, which is multi-affine in $\sigma$ according to Equation~\eqref{multiaffine}. Moreover, since in~\eqref{multiaffine} each complete instantiation assigns exactly one value to each decision variable $\mathcal{D}_i$, every monomial of $F_{\mathcal{N}_{\mathcal{DT}}}$ contains at most one factor $\sigma(d)$ from each $\mathbb{D}_i^s$.
Finally let
\begin{equation*}
F(\sigma) = \sum_{u\in\mathcal{U}} \mu_u \cdot F_{\mathcal{N}_\mathcal{DT}}(U_u=1\mid\sigma) = \EU(\sigma \mid \mathcal{DT}).
\end{equation*}
\end{proof}

\section{Proof of Corollary~1}
\begin{proof}
This is the standard observation that a multi-affine function on a product of simplices attains its maximum at a vertex \cite{bertsekas1997nonlinear}. Pick any maximizer $\sigma^\star \in \Omega$ and fix all its coordinates outside one semantic decision domain $\mathbb{D}_i^s=\{d_{i,1},\ldots,d_{i,l},d_{i,\bot}\}$. By Prop.~1, the restriction of $F$ to that block is multi-affine:
\begin{equation}
\label{cor}
F(\sigma(d_{i,1}),\ldots,\sigma(d_{i,l}),\sigma(d_{i,\bot}))=\sum_{d \in \mathbb{D}_i^s} Q_d\cdot\sigma(d),
\end{equation}
where each $Q_d$ is a constant determined by $\sigma^\star$. The maximum of the restricted $F$ over $d \in \mathbb{D}_i^s$ is attained by setting
$\sigma(d^\star)=1$ for some $d^\star \in \arg\max_{d \in \mathbb{D}_i^s} Q_{d}$, and $\sigma(d)=0$ for all $d \neq d^\star$. Applying the argument to each
decision domain in turn yields a deterministic maximizer.
\end{proof}

\section{Proof of Proposition~2}
\begin{proof}
By Prop.~1, each monomial of $F$ contains at most one decision $d_{i,j}$ from each domain $\mathbb{D}_i^s$, and the raw-to-semantic translation ensures that each $d_{i,j}$ is multi-affine in $D_i^r$; since different $D_i^r$ are disjoint, $F$ is multi-affine in $D^r$.
\end{proof}

\section{Proof of Proposition~3}
\begin{proof}
Restrict attention to one semantic decision domain $\mathbb{D}_i^s=(d_{i,1},\ldots,d_{i,l},d_{i,\bot})$ and its associated raw decision block $D_i^r=(X_{i,1},\ldots,X_{i,l})$. Let $(x_{i,1},\ldots,x_{i,l})$ be the assignment on $D_i^r$, extracted from the current raw strategy assignment $\mathbf{x}$ on $D^r$. To simplify notation, we omit the block index. By~\eqref{cor}, after fixing all coordinates outside $\mathbb{D}_i^s$, we have
\begin{equation*}
F(d_1,\ldots,d_l,d_{\bot}) = Q_1 d_1 + \cdots + Q_l d_l + Q_{\bot} d_{\bot},
\end{equation*}
where the coefficients $Q_1,\ldots,Q_l,Q_{\bot}$ are precisely the semantic decision gradients to be recovered. Applying the raw-to-semantic translation:
\begin{equation}
\label{raw-expanded}
\begin{aligned}
&F(x_1,\ldots,x_l) = x_1Q_1 + (1-x_1)x_2Q_2 + \cdots \\
&\quad + \Bigl(\prod_{k<l}(1-x_k)\Bigr)x_lQ_l
   + \Bigl(\prod_{k=1}^{l}(1-x_k)\Bigr)Q_{\bot}.
\end{aligned}
\end{equation}
For $i=1,\ldots,l$, let $h_i=\partial F/\partial x_i$ denote the raw decision gradients. Define
\begin{equation}
\label{eq:sdef}
S_i = x_iQ_i + (1-x_i)S_{i+1} \quad (i=l,\ldots,1),
\end{equation}
with $S_{l+1} = Q_{\bot}$. Unrolling \eqref{eq:sdef} gives $S_1 = F(\mathbf{x})$. Let
\begin{equation*}
P_1=1,\qquad
P_i=\prod_{k<i}(1-x_k)\quad (i=2,\ldots,l).
\end{equation*}

Note that the derivative of $F$ with respect to $x_i$ only affects the suffix of~\eqref{raw-expanded} starting at position $i$, therefore
\begin{equation*}
h_i=P_i\,(Q_i-S_{i+1}).
\end{equation*}
Assuming $x_i \in (0,1)$ for all $i$ (during gradient updates), we have $P_i>0$. Writing $\Delta_i=\frac{h_i}{P_i}$, we obtain
\begin{equation}
\label{eq:rec1}
Q_i=S_{i+1}+\Delta_i.
\end{equation} 
Substituting this expression into~\eqref{eq:sdef} gives
\begin{equation}
\label{eq:rec2}
S_i=S_{i+1}+x_i\Delta_i.
\end{equation}
Equations~\eqref{eq:rec1} and~\eqref{eq:rec2} combine into the recurrence
\begin{equation*}
S_{i+1}=S_i-x_i\Delta_i,\quad
Q_i=S_i+(1-x_i)\Delta_i \quad (i=1,\ldots,l).
\end{equation*}
Starting from $S_1=F(\mathbf{x})$, this recurrence takes as inputs the raw gradients $h_i$ and the raw assignment $\mathbf{x}$, and outputs the semantic decision gradients $Q_i$ (with $Q_\bot = S_{l+1}$) in one $O(l)$ sweep over the raw decision block. Summing over all raw decision blocks yields the claimed $O(|D^r|)$ aggregate.
\end{proof}

\section{Benchmark Setting Details}
Below we describe the construction of each benchmark used in our experimental evaluation.

\begin{figure}[t]
\centering
\includegraphics[width=0.9\columnwidth]{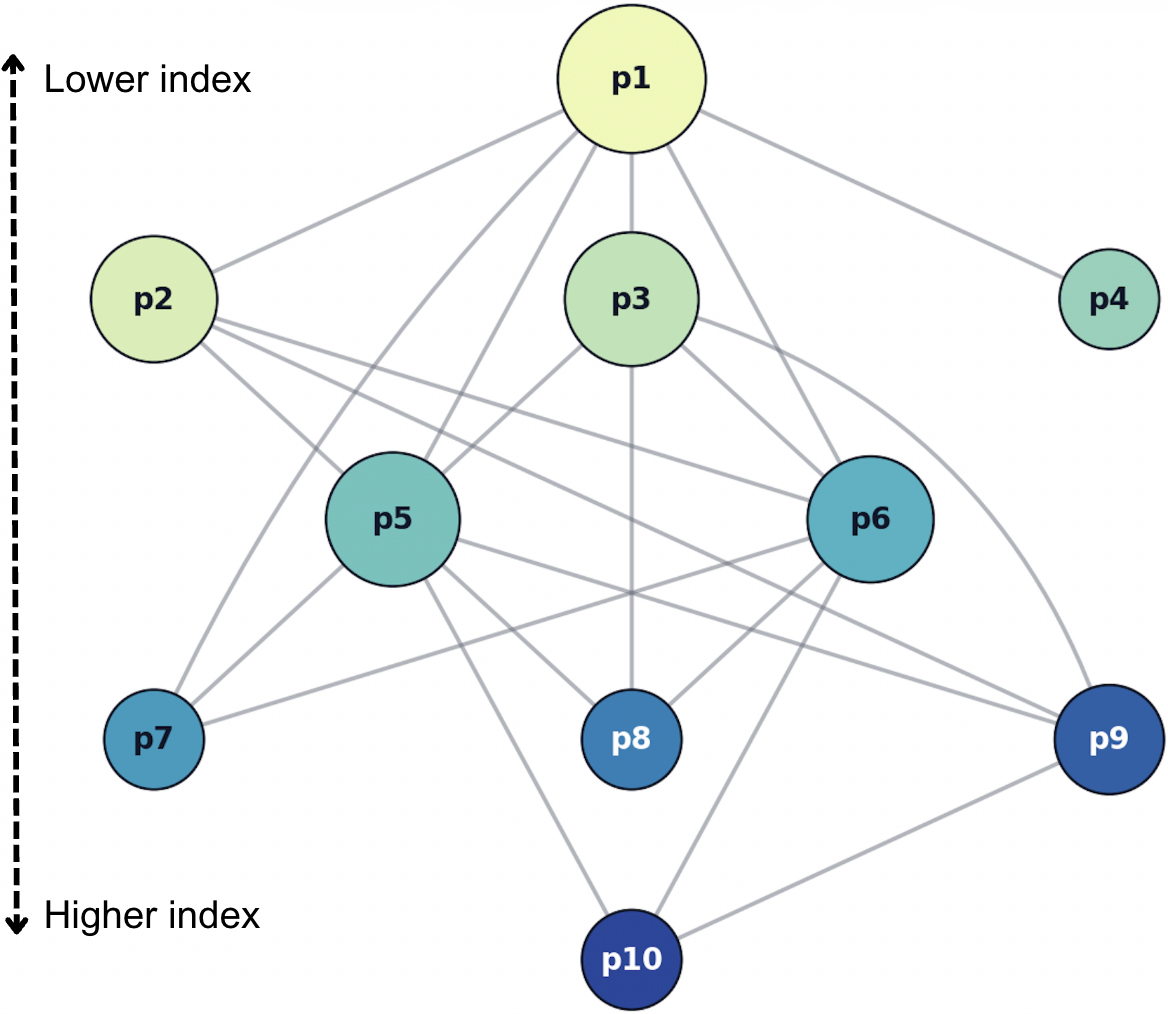}
\caption{A trust network generated by the Barab\'asi--Albert graph model with $n=10$, $m=3$, and $seed=0$. Every trust edge is directed from a higher-index node to a lower-index node (arrowheads are omitted for readability).}
\label{fig:appendix-trust-graph}
\end{figure}

\paragraph{viral.}
An agent decides whom to \emph{market} to in a directed trust network, i.e., $?::\texttt{market}(p)$, where $p$ is a person. Marketing incurs a cost and each purchase yields a reward.
A person may \emph{buy} either from direct marketing or through the underlying trust network, which is generated using the Barab\'asi--Albert model~\cite{barabasi1999emergence} via NetworkX~\cite{hagberg2007exploring}: for each network size $n$ with attachment parameter $m=3$, we produce five random trust networks (seed 0--4) with $m(n-m)$ directed trust edges. Each trust network yields a DTLP after decision and utility insertion.
Figure~\ref{fig:appendix-trust-graph} shows an example trust network. The corresponding DTLP is provided in Listing~\ref{lst:appendix-vm-program}.

\begin{lstlisting}[
  caption={The DTLP corresponding to the trust network instance in Figure~\ref{fig:appendix-trust-graph}.},
  label={lst:appendix-vm-program},
  basicstyle=\ttfamily\footnotesize,
  language=prolog
]
% People
person(p1).  person(p2).  person(p3).  
person(p4).  person(p5).  person(p6).  
person(p7).  person(p8).  person(p9).  
person(p10).

% Decisions
?::market(P):- person(P).

% Marketing effectiveness
0.3::from_marketing(P):- person(P).

% Trust network: trusts(from, to)
trusts(p2, p1).   trusts(p3, p1).   
trusts(p4, p1).   trusts(p5, p1).   
trusts(p5, p2).   trusts(p5, p3).
trusts(p6, p1).   trusts(p6, p2).
trusts(p6, p3).   trusts(p7, p1).   
trusts(p7, p5).   trusts(p7, p6).
trusts(p8, p3).   trusts(p8, p5).
trusts(p8, p6).   trusts(p9, p2).
trusts(p9, p3).   trusts(p9, p5).
trusts(p10, p5).  trusts(p10, p6).
trusts(p10, p9).

% Viral transmission on trust links
0.4::viral(X, Y):- trusts(X, Y).

% Buying behavior
buys(P):- market(P), from_marketing(P).
buys(X):- trusts(X,Y), buys(Y), viral(X,Y).

% Utilities
utility(market(P),-2):- person(P).
utility(buys(P),5):- person(P).
\end{lstlisting}

\paragraph{c-viral.} c-viral augments viral with a targeting budget: people are partitioned into disjoint communities of a fixed size (set to $3$), and the agent may market to at most one person per community, i.e., $?::\texttt{market}(p_{c,1}); ?::\texttt{market}(p_{c,2}); ?::\texttt{market}(p_{c,3})$. As the current implementations of AMC-u and aspmc do not support multi-head decision clauses, we encode these directly in their DTLPs using the binary encoding of Section~3.

\paragraph{bn.}
bn applies the procedure in Derkinderen and De Raedt~\shortcite{derkinderen2020algebraic} to lift BNs into DTLPs. A BN is first translated into an equivalent ground PLP using the ProbLog system~\cite{de2007problog}. The PLP is then transformed into a DTLP by converting each binary root node of the BN into a decision; utilities are generated by considering each atom $q$ in the PLP: $utility(q,v)$ ($v\in\mathbb{Z}$ uniformly sampled from $\{-50,\ldots,50\}$) is added with probability $0.7$/$0.7$/$0.7$/$0.5$ for Asia/Child/Alarm/Win95pts, respectively, to control the number of utilities. Using this procedure, we generate ten DTLPs for each BN, yielding forty DTLPs in total.

\section{Hyperparameters}
\label{sec:hyperparameters}
The hyperparameters used for our experimental evaluation are listed in Table~\ref{tab:hyperparameters}.
\begin{table}[t]
  \centering
  \footnotesize
  \setlength{\tabcolsep}{4pt}
  \begin{tabular}{@{}>{\raggedright\arraybackslash}p{0.30\columnwidth}>{\raggedright\arraybackslash}p{0.66\columnwidth}@{}}
    \toprule
    \textbf{Figures and Tables} & \textbf{Values} \\
    \midrule
    Figs.~3,4, Tables~1,2 & DTLPAC initialization seed: random (system clock); dynamic step size \\
     & AMC-u initialization seed 5 (default); dynamic step size \\
     & DTProbLog\textsubscript{lc} initializes at decisions with positive utilities (default) \\
     & Timeouts are counted as 3600\,s for mean runtimes \\
    \midrule
    Table~\ref{tab:ablation} & DTLPAC initialization seed 0 (shared by all configurations); dynamic step size \\
    \bottomrule
  \end{tabular}
  \caption{Hyperparameters.}
  \label{tab:hyperparameters}
\end{table}

\section{Ablation Study: Semantic vs. Raw Strategy Space Optimization}
We compare semantic and raw strategy space optimization using c-viral with community size 15, so that the asymmetry caused by the raw-to-semantic translation~(5) has a wide span for each decision clause. Based on DTLPAC\textsubscript{ec} with polishing disabled, we vary two factors of its gradient ascent stage and one aspect of the encoding of c-viral DTLPs:
\begin{itemize}[nosep,leftmargin=*]
    \item \textbf{Optimization space.} Semantic or raw, both relying on the exponentiated gradient ascent described in Sec.~4. The former updates by semantic decision domain $\mathbb{D}_i^s$ and the latter by individual binary decision variable $X_{i,j}$.
    \item \textbf{Initialization.} Symmetric Dirichlet draw per $\mathbb{D}_i^s$ in semantic space or uniform draw per $X_{i,j}$ in raw space.\footnote{When the initialization and optimization spaces differ, the initial strategy is translated by the raw-to-semantic translation~(5) or its inverse.}
    \item \textbf{Decision order.} Order of the decision atoms in each decision clause: default, i.e., $?::\texttt{market}(p_{c,1});?::\texttt{market}(p_{c,2});\ldots; ?::\texttt{market}(p_{c,15})$, or reversed.
\end{itemize}

\begin{table}[h]
\centering
\small
\begin{tabular}{llrrrr}
\toprule
& & \multicolumn{2}{c}{Default} & \multicolumn{2}{c}{Reversed} \\
\cmidrule(lr){3-4} \cmidrule(lr){5-6}
Space & Initialization & Mean & Max & Mean & Max \\
\midrule
Semantic & Dirichlet per $\mathbb{D}_i^s$ & 0.003 & 0.20 & 0.003  & 0.20  \\
Semantic & Uniform per $X_{i,j}$          & 0.02 & 0.12 & 0.04  & 0.28  \\
Raw      & Dirichlet per $\mathbb{D}_i^s$ & 0.34 & 3.18 & 6.67  & 37.61 \\
Raw      & Uniform per $X_{i,j}$          & 2.83 & 9.00 & 64.81 & 81.74 \\
\bottomrule
\end{tabular}
\caption{Expected utility loss (\%) comparison. Mean and max values are per restart and taken over ten restarts on each of fifteen c-viral DTLPs with trust network size 90, 105, and 120 (five each). Hyperparameters are listed in Table~\ref{tab:hyperparameters}.}
\label{tab:ablation}
\end{table}

Table~\ref{tab:ablation} shows the expected utility loss per restart against the best expected utility found by the main DTLPAC\textsubscript{ec} approach (Semantic \& Dirichlet \& Default). We observe that semantic strategy space optimization is barely affected by the decision order and the initialization. In contrast, raw strategy space optimization suffers from both. These results confirm both drawbacks of raw strategy space optimization identified in Sec.~4, which semantic strategy space optimization avoids.

\bibliography{references}

@inproceedings{vennekens2004logic,
  author       = {Joost Vennekens and
                  Sofie Verbaeten and
                  Maurice Bruynooghe},
  editor       = {Bart Demoen and
                  Vladimir Lifschitz},
  title        = {Logic Programs with Annotated Disjunctions},
  booktitle    = {Logic Programming, 20th International Conference, {ICLP} 2004},
  series       = {Lecture Notes in Computer Science},
  volume       = {3132},
  pages        = {431--445},
  publisher    = {Springer},
  year         = {2004},
  url          = {https://doi.org/10.1007/978-3-540-27775-0\_30},
  doi          = {10.1007/978-3-540-27775-0\_30},
  bibsource    = {dblp computer science bibliography, https://dblp.org}
}

@book{riguzzi2023foundations,
  title={Foundations of Probabilistic Logic Programming: Languages, semantics, inference and learning},
  author={Riguzzi, Fabrizio},
  year={2022},
  publisher={River Publishers}
}

@article{darwiche2003differential,
  author       = {Adnan Darwiche},
  title        = {A differential approach to inference in Bayesian networks},
  journal      = {J. {ACM}},
  volume       = {50},
  number       = {3},
  pages        = {280--305},
  year         = {2003},
  url          = {https://doi.org/10.1145/765568.765570},
  doi          = {10.1145/765568.765570},
  bibsource    = {dblp computer science bibliography, https://dblp.org}
}

@inproceedings{derkinderen2020algebraic,
  author       = {Vincent Derkinderen and
                  Luc {De Raedt}},
  editor       = {Giuseppe De Giacomo and
                  Alejandro Catal{\'{a}} and
                  Bistra Dilkina and
                  Michela Milano and
                  Sen{\'{e}}n Barro and
                  Alberto Bugar{\'{\i}}n and
                  J{\'{e}}r{\^{o}}me Lang},
  title        = {Algebraic Circuits for Decision Theoretic Inference and Learning},
  booktitle    = {{ECAI} 2020 - 24th European Conference on Artificial Intelligence},
  series       = {Frontiers in Artificial Intelligence and Applications},
  volume       = {325},
  pages        = {2569--2576},
  publisher    = {{IOS} Press},
  year         = {2020},
  url          = {https://doi.org/10.3233/FAIA200392},
  doi          = {10.3233/FAIA200392},
  bibsource    = {dblp computer science bibliography, https://dblp.org}
}

@inproceedings{darwiche2011sdd,
  author       = {Adnan Darwiche},
  editor       = {Toby Walsh},
  title        = {{SDD:} {A} New Canonical Representation of Propositional Knowledge
                  Bases},
  booktitle    = {{IJCAI} 2011, Proceedings of the 22nd International Joint Conference on Artificial Intelligence},
  pages        = {819--826},
  publisher    = {{IJCAI/AAAI}},
  year         = {2011},
  url          = {https://doi.org/10.5591/978-1-57735-516-8/IJCAI11-143},
  doi          = {10.5591/978-1-57735-516-8/IJCAI11-143},
  bibsource    = {dblp computer science bibliography, https://dblp.org}
}

@inproceedings{van2010dtproblog,
  author       = {Guy {Van den Broeck} and
                  Ingo Thon and
                  Martijn van Otterlo and
                  Luc {De Raedt}},
  editor       = {Maria Fox and
                  David Poole},
  title        = {DTProbLog: {A} Decision-Theoretic Probabilistic Prolog},
  booktitle    = {Proceedings of the Twenty-Fourth {AAAI} Conference on Artificial Intelligence,
                  {AAAI} 2010},
  pages        = {1217--1222},
  publisher    = {{AAAI} Press},
  year         = {2010},
  url          = {https://doi.org/10.1609/aaai.v24i1.7755},
  doi          = {10.1609/AAAI.V24I1.7755},
  bibsource    = {dblp computer science bibliography, https://dblp.org}
}

@article{bryant1986graph,
  author       = {Randal E. Bryant},
  title        = {Graph-Based Algorithms for Boolean Function Manipulation},
  journal      = {{IEEE} Trans. Computers},
  volume       = {35},
  number       = {8},
  pages        = {677--691},
  year         = {1986},
  url          = {https://doi.org/10.1109/TC.1986.1676819},
  doi          = {10.1109/TC.1986.1676819},
  bibsource    = {dblp computer science bibliography, https://dblp.org}
}

@inproceedings{shterionov2015most,
  author       = {Dimitar Sht. Shterionov and
                  Joris Renkens and
                  Jonas Vlasselaer and
                  Angelika Kimmig and
                  Wannes Meert and
                  Gerda Janssens},
  editor       = {Jesse Davis and
                  Jan Ramon},
  title        = {The Most Probable Explanation for Probabilistic Logic Programs with
                  Annotated Disjunctions},
  booktitle    = {Inductive Logic Programming - 24th International Conference, {ILP}
                  2014},
  series       = {Lecture Notes in Computer Science},
  volume       = {9046},
  pages        = {139--153},
  publisher    = {Springer},
  year         = {2014},
  url          = {https://doi.org/10.1007/978-3-319-23708-4\_10},
  doi          = {10.1007/978-3-319-23708-4\_10},
  bibsource    = {dblp computer science bibliography, https://dblp.org}
}

@article{kivinen1997exponentiated,
  author       = {Jyrki Kivinen and
                  Manfred K. Warmuth},
  title        = {Exponentiated Gradient Versus Gradient Descent for Linear Predictors},
  journal      = {Inf. Comput.},
  volume       = {132},
  number       = {1},
  pages        = {1--63},
  year         = {1997},
  url          = {https://doi.org/10.1006/inco.1996.2612},
  doi          = {10.1006/INCO.1996.2612},
  bibsource    = {dblp computer science bibliography, https://dblp.org}
}

@inproceedings{de2007problog,
  author       = {Luc {De Raedt} and
                  Angelika Kimmig and
                  Hannu Toivonen},
  editor       = {Manuela M. Veloso},
  title        = {ProbLog: {A} Probabilistic Prolog and Its Application in Link Discovery},
  booktitle    = {{IJCAI} 2007, Proceedings of the 20th International Joint Conference
                  on Artificial Intelligence},
  pages        = {2462--2467},
  year         = {2007},
  url          = {http://ijcai.org/Proceedings/07/Papers/396.pdf},
  bibsource    = {dblp computer science bibliography, https://dblp.org}
}

@article{fierens2015inference,
  author       = {Daan Fierens and
                  Guy {Van den Broeck} and
                  Joris Renkens and
                  Dimitar Sht. Shterionov and
                  Bernd Gutmann and
                  Ingo Thon and
                  Gerda Janssens and
                  Luc {De Raedt}},
  title        = {Inference and learning in probabilistic logic programs using weighted
                  Boolean formulas},
  journal      = {Theory Pract. Log. Program.},
  volume       = {15},
  number       = {3},
  pages        = {358--401},
  year         = {2015},
  url          = {https://doi.org/10.1017/S1471068414000076},
  doi          = {10.1017/S1471068414000076},
  bibsource    = {dblp computer science bibliography, https://dblp.org}
}

@book{de2016statistical,
  author       = {Luc {De Raedt} and
                  Kristian Kersting and
                  Sriraam Natarajan and
                  David Poole},
  title        = {Statistical Relational Artificial Intelligence: Logic, Probability,
                  and Computation},
  series       = {Synthesis Lectures on Artificial Intelligence and Machine Learning},
  publisher    = {Morgan {\&} Claypool Publishers},
  year         = {2016},
  url          = {https://doi.org/10.2200/S00692ED1V01Y201601AIM032},
  doi          = {10.2200/S00692ED1V01Y201601AIM032},
  isbn         = {978-3-031-00022-5},
  bibsource    = {dblp computer science bibliography, https://dblp.org}
}

@book{koller2009probabilistic,
  author       = {Daphne Koller and
                  Nir Friedman},
  title        = {Probabilistic Graphical Models - Principles and Techniques},
  publisher    = {{MIT} Press},
  year         = {2009},
  url          = {http://mitpress.mit.edu/catalog/item/default.asp?ttype=2\&tid=11886},
  isbn         = {978-0-262-01319-2},
  bibsource    = {dblp computer science bibliography, https://dblp.org}
}

@article{darwiche2002knowledge,
  author       = {Adnan Darwiche and
                  Pierre Marquis},
  title        = {A Knowledge Compilation Map},
  journal      = {J. Artif. Intell. Res.},
  volume       = {17},
  pages        = {229--264},
  year         = {2002},
  url          = {https://doi.org/10.1613/jair.989},
  doi          = {10.1613/JAIR.989},
  bibsource    = {dblp computer science bibliography, https://dblp.org}
}

@article{chavira2008probabilistic,
  author       = {Mark Chavira and
                  Adnan Darwiche},
  title        = {On probabilistic inference by weighted model counting},
  journal      = {Artif. Intell.},
  volume       = {172},
  number       = {6-7},
  pages        = {772--799},
  year         = {2008},
  url          = {https://doi.org/10.1016/j.artint.2007.11.002},
  doi          = {10.1016/J.ARTINT.2007.11.002},
  bibsource    = {dblp computer science bibliography, https://dblp.org}
}

@article{eiter2024aspmc,
  author       = {Thomas Eiter and
                  Markus Hecher and
                  Rafael Kiesel},
  title        = {aspmc: New frontiers of algebraic answer set counting},
  journal      = {Artif. Intell.},
  volume       = {330},
  pages        = {104109},
  year         = {2024},
  url          = {https://doi.org/10.1016/j.artint.2024.104109},
  doi          = {10.1016/J.ARTINT.2024.104109},
  bibsource    = {dblp computer science bibliography, https://dblp.org}
}

@book{lloyd1987foundations,
  author       = {John W. Lloyd},
  title        = {Foundations of Logic Programming, 2nd Edition},
  publisher    = {Springer},
  year         = {1987},
  url          = {https://doi.org/10.1007/978-3-642-83189-8},
  doi          = {10.1007/978-3-642-83189-8},
  isbn         = {3-540-18199-7},
  bibsource    = {dblp computer science bibliography, https://dblp.org}
}

@article{kiesel2022efficient,
  author       = {Rafael Kiesel and
                  Pietro Totis and
                  Angelika Kimmig},
  title        = {Efficient Knowledge Compilation Beyond Weighted Model Counting},
  journal      = {Theory Pract. Log. Program.},
  volume       = {22},
  number       = {4},
  pages        = {505--522},
  year         = {2022},
  url          = {https://doi.org/10.1017/S147106842200014X},
  doi          = {10.1017/S147106842200014X},
  bibsource    = {dblp computer science bibliography, https://dblp.org}
}

@inproceedings{domingos2001mining,
  author       = {Pedro M. Domingos and
                  Matthew Richardson},
  editor       = {Doheon Lee and
                  Mario Schkolnick and
                  Foster J. Provost and
                  Ramakrishnan Srikant},
  title        = {Mining the network value of customers},
  booktitle    = {Proceedings of the seventh {ACM} {SIGKDD} international conference
                  on Knowledge discovery and data mining},
  pages        = {57--66},
  publisher    = {{ACM}},
  year         = {2001},
  url          = {https://doi.org/10.1145/502512.502525},
  doi          = {10.1145/502512.502525},
  bibsource    = {dblp computer science bibliography, https://dblp.org}
}

@article{barabasi1999emergence,
  title={Emergence of scaling in random networks},
  author={Barab{\'a}si, Albert-L{\'a}szl{\'o} and Albert, R{\'e}ka},
  journal={science},
  volume={286},
  number={5439},
  pages={509--512},
  year={1999},
  publisher={American Association for the Advancement of Science}
}

@article{riguzzi2011pita,
  author       = {Fabrizio Riguzzi and
                  Terrance Swift},
  title        = {The {PITA} system: Tabling and answer subsumption for reasoning under
                  uncertainty},
  journal      = {Theory Pract. Log. Program.},
  volume       = {11},
  number       = {4-5},
  pages        = {433--449},
  year         = {2011},
  url          = {https://doi.org/10.1017/S147106841100010X},
  doi          = {10.1017/S147106841100010X},
  bibsource    = {dblp computer science bibliography, https://dblp.org}
}

@inproceedings{taisuke1995statistical,
  author       = {Taisuke Sato},
  editor       = {Leon Sterling},
  title        = {A Statistical Learning Method for Logic Programs with Distribution
                  Semantics},
  booktitle    = {Logic Programming, Proceedings of the Twelfth International Conference
                  on Logic Programming},
  pages        = {715--729},
  publisher    = {{MIT} Press},
  year         = {1995},
  bibsource    = {dblp computer science bibliography, https://dblp.org}
}

@article{shachter1986evaluating,
  author       = {Ross D. Shachter},
  title        = {Evaluating Influence Diagrams},
  journal      = {Oper. Res.},
  volume       = {34},
  number       = {6},
  pages        = {871--882},
  year         = {1986},
  url          = {https://doi.org/10.1287/opre.34.6.871},
  doi          = {10.1287/OPRE.34.6.871},
  bibsource    = {dblp computer science bibliography, https://dblp.org}
}

@article{darwiche2001decomposable,
  author       = {Adnan Darwiche},
  title        = {Decomposable negation normal form},
  journal      = {J. {ACM}},
  volume       = {48},
  number       = {4},
  pages        = {608--647},
  year         = {2001},
  url          = {https://doi.org/10.1145/502090.502091},
  doi          = {10.1145/502090.502091},
  bibsource    = {dblp computer science bibliography, https://dblp.org}
}

@article{van1991well,
  author       = {Allen Van Gelder and
                  Kenneth A. Ross and
                  John S. Schlipf},
  title        = {The Well-Founded Semantics for General Logic Programs},
  journal      = {J. {ACM}},
  volume       = {38},
  number       = {3},
  pages        = {620--650},
  year         = {1991},
  url          = {https://doi.org/10.1145/116825.116838},
  doi          = {10.1145/116825.116838},
  bibsource    = {dblp computer science bibliography, https://dblp.org}
}

@article{roth1996hardness,
  author       = {Dan Roth},
  title        = {On the Hardness of Approximate Reasoning},
  journal      = {Artif. Intell.},
  volume       = {82},
  number       = {1-2},
  pages        = {273--302},
  year         = {1996},
  url          = {https://doi.org/10.1016/0004-3702(94)00092-1},
  doi          = {10.1016/0004-3702(94)00092-1},
  bibsource    = {dblp computer science bibliography, https://dblp.org}
}

@article{bertsekas1997nonlinear,
author = {D P Bertsekas},
title = {Nonlinear Programming},
journal = {Journal of the Operational Research Society},
volume = {48},
number = {3},
pages = {334--334},
year = {1997},
publisher = {Taylor \& Francis},
doi = {10.1057/palgrave.jors.2600425},
URL = {https://doi.org/10.1057/palgrave.jors.2600425},
eprint = {https://doi.org/10.1057/palgrave.jors.2600425}
}

@techreport{hagberg2007exploring,
  title={Exploring network structure, dynamics, and function using NetworkX},
  author={Hagberg, Aric and Swart, Pieter J and Schult, Daniel A},
  year={2007},
  institution={Los Alamos National Laboratory (LANL)}
}

@inproceedings{kimmig2008efficient,
  author       = {Angelika Kimmig and
                  V{\'{\i}}tor Santos Costa and
                  Ricardo Rocha and
                  Bart Demoen and
                  Luc {De Raedt}},
  editor       = {Maria Garcia de la Banda and
                  Enrico Pontelli},
  title        = {On the Efficient Execution of ProbLog Programs},
  booktitle    = {Logic Programming, 24th International Conference, {ICLP} 2008},
  series       = {Lecture Notes in Computer Science},
  volume       = {5366},
  pages        = {175--189},
  publisher    = {Springer},
  year         = {2008},
  url          = {https://doi.org/10.1007/978-3-540-89982-2\_22},
  doi          = {10.1007/978-3-540-89982-2\_22},
  bibsource    = {dblp computer science bibliography, https://dblp.org}
}

@inproceedings{bragaglia2010approximate,
  author       = {Stefano Bragaglia and
                  Fabrizio Riguzzi},
  editor       = {Paolo Frasconi and
                  Francesca A. Lisi},
  title        = {Approximate Inference for Logic Programs with Annotated Disjunctions},
  booktitle    = {Inductive Logic Programming - 20th International Conference, {ILP}},
  series       = {Lecture Notes in Computer Science},
  volume       = {6489},
  pages        = {30--37},
  publisher    = {Springer},
  year         = {2010},
  url          = {https://doi.org/10.1007/978-3-642-21295-6\_7},
  doi          = {10.1007/978-3-642-21295-6\_7},
  bibsource    = {dblp computer science bibliography, https://dblp.org}
}

@article{lauritzen1988local,
  title={Local computations with probabilities on graphical structures and their application to expert systems},
  author={Lauritzen, Steffen L and Spiegelhalter, David J},
  journal={Journal of the Royal Statistical Society: Series B (Methodological)},
  volume={50},
  number={2},
  pages={157--194},
  year={1988},
  publisher={Wiley Online Library}
}

@inproceedings{beinlich1989alarm,
  author       = {Ingo A. Beinlich and
                  Henri Jacques Suermondt and
                  R. Martin Chavez and
                  Gregory F. Cooper},
  editor       = {Jim Hunter and
                  John Cookson and
                  Jeremy Wyatt},
  title        = {The {ALARM} Monitoring System: {A} Case Study with two Probabilistic
                  Inference Techniques for Belief Networks},
  booktitle    = {{AIME} 89, Second European Conference on Artificial Intelligence in
                  Medicine},
  series       = {Lecture Notes in Medical Informatics},
  volume       = {38},
  pages        = {247--256},
  publisher    = {Springer},
  year         = {1989},
  url          = {https://doi.org/10.1007/978-3-642-93437-7\_28},
  doi          = {10.1007/978-3-642-93437-7\_28},
  bibsource    = {dblp computer science bibliography, https://dblp.org}
}

@misc{bnlearn,
  author       = {Scutari, Marco},
  title        = {Bnlearn: Bayesian network repository},
  howpublished = {\url{https://www.bnlearn.com/bnrepository/}},
  note         = {Accessed: 2026-05-01},
  year = {2022}
}

@inproceedings{manhaeve2018deepproblog,
  author       = {Robin Manhaeve and
                  Sebastijan Dumancic and
                  Angelika Kimmig and
                  Thomas Demeester and
                  Luc {De Raedt}},
  editor       = {Samy Bengio and
                  Hanna M. Wallach and
                  Hugo Larochelle and
                  Kristen Grauman and
                  Nicol{\`{o}} Cesa{-}Bianchi and
                  Roman Garnett},
  title        = {DeepProbLog: Neural Probabilistic Logic Programming},
  booktitle    = {Advances in Neural Information Processing Systems 31: Annual Conference
                  on Neural Information Processing Systems 2018, NeurIPS 2018},
  pages        = {3753--3763},
  year         = {2018},
  url          = {https://proceedings.neurips.cc/paper/2018/hash/dc5d637ed5e62c36ecb73b654b05ba2a-Abstract.html},
  bibsource    = {dblp computer science bibliography, https://dblp.org}
}

@article{heckerman1995decision,
  author       = {David Heckerman and
                  John S. Breese and
                  Koos Rommelse},
  title        = {Decision-Theoretic Troubleshooting},
  journal      = {Commun. {ACM}},
  volume       = {38},
  number       = {3},
  pages        = {49--57},
  year         = {1995},
  url          = {https://doi.org/10.1145/203330.203341},
  doi          = {10.1145/203330.203341},
  bibsource    = {dblp computer science bibliography, https://dblp.org}
}

@article{apt1991acyclic,
  author       = {Krzysztof R. Apt and
                  Marc Bezem},
  title        = {Acyclic Programs},
  journal      = {New Gener. Comput.},
  volume       = {9},
  number       = {3/4},
  pages        = {335--364},
  year         = {1991},
  url          = {https://doi.org/10.1007/BF03037168},
  doi          = {10.1007/BF03037168},
  bibsource    = {dblp computer science bibliography, https://dblp.org}
}

@article{latour2022exact,
  author  = {Latour, Anna L. D. and Babaki, Behrouz and Fokkinga, Dani{\"e}l and Anastacio, Marie and Hoos, Holger H. and Nijssen, Siegfried},
  title   = {Exact stochastic constraint optimisation with applications in network analysis},
  journal = {Artificial Intelligence},
  volume  = {304},
  pages   = {103650},
  year    = {2022},
  doi     = {10.1016/j.artint.2021.103650}
}

@article{DBLP:journals/fmsd/BaharFGHMPS97,
  author       = {R. Iris Bahar and
                  Erica A. Frohm and
                  Charles M. Gaona and
                  Gary D. Hachtel and
                  Enrico Macii and
                  Abelardo Pardo and
                  Fabio Somenzi},
  title        = {Algebraic Decision Diagrams and Their Applications},
  journal      = {Formal Methods Syst. Des.},
  volume       = {10},
  number       = {2/3},
  pages        = {171--206},
  year         = {1997},
  url          = {https://doi.org/10.1023/A:1008699807402},
  doi          = {10.1023/A:1008699807402},
  bibsource    = {dblp computer science bibliography, https://dblp.org}
}

@incollection{spiegelhalter1992learning,
  author    = {Spiegelhalter, David J. and Cowell, Robert G.},
  title     = {Learning in Probabilistic Expert Systems},
  booktitle = {Bayesian Statistics 4: Proceedings of the Fourth Valencia International Meeting},
  editor    = {Bernardo, J. M. and Berger, J. O. and Dawid, A. P. and Smith, A. F. M.},
  pages     = {447--465},
  publisher = {Clarendon Press},
  address   = {Oxford},
  year      = {1992}
}

\end{document}